%% file: main.tex
\documentclass[10pt,twocolumn,letterpaper]{article}

 \usepackage[pagenumbers]{cvpr} % To force page numbers, e.g. for an arXiv version

\input{preamble}

\definecolor{cvprblue}{rgb}{0.21,0.49,0.74}
\usepackage[pagebackref,breaklinks,colorlinks,allcolors=cvprblue]{hyperref}

\def\confName{CVPR}
\def\confYear{2027}

\title{RoCoCo: Role-Controllable Co-Generation of Video and 3D Motion for Two-Person Interactions}

\author{Maksat Kengeskanov
\quad
Nina Konovalova
\quad
Ramazan Fazylov
\quad
Fabio Pizzati
\quad
Ivan Laptev\\
Mohamed bin Zayed University of Artificial Intelligence (MBZUAI)\\
{\tt\small maksat.kengeskanov@mbzuai.ac.ae}\quad
{\small Project page: \href{https://kmaksatk.github.io/rococo}{\texttt{kmaksatk.github.io/rococo}}}
}

\begin{document}
\twocolumn[{%
\renewcommand\twocolumn[1][]{#1}%  
\maketitle
\begin{center}
\centering
\captionsetup{type=figure}
\vspace{-20pt}
\includegraphics[width=\textwidth]{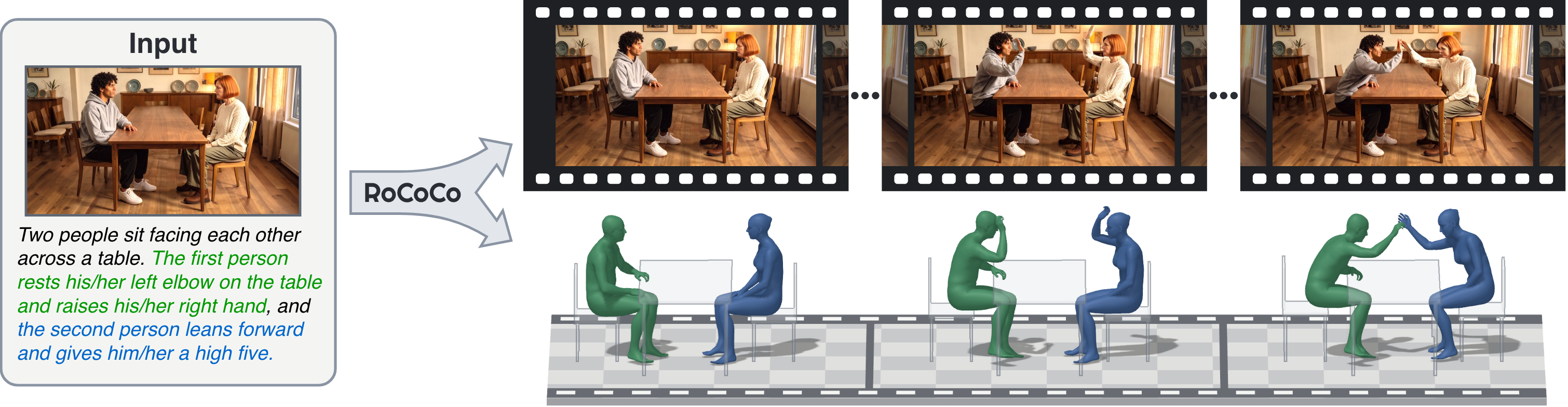}
\caption{Given a first frame and an interaction caption, \textbf{\methodname{}} co-generates the video and the 3D motion of both people. Co-generation helps to ground 3D poses in the environment while role control through additional captions provides better interaction quality. Each person follows the caption shown in their color. The user assigns per-person captions to the people in the frame. \textit{Table/chairs shown for reference.}}
\label{fig:teaser}
\end{center}%
\vspace{-4pt}
}]

\input{sec/0_abstract}

\input{sec/1_intro}

\input{sec/2_relatedworks}

\input{sec/3_methodology}

\input{sec/4_experiments}

\input{sec/5_results}

\input{sec/6_ablation}

\input{sec/7_conclusion}
{
    \small
    \bibliographystyle{ieeenat_fullname}
    \bibliography{main,supp}
}

\appendix
\input{sec/X_suppl}

\end{document}

%% file: preamble.tex
\usepackage{listings}
\usepackage{afterpage}
\usepackage{xspace}
\newcommand{\methodname}{RoCoCo\xspace}

\makeatletter
\def\abstract{%
   \iftoggle{cvprpagenumbers}{}{\thispagestyle{empty}}%
   \centerline{\large\bf Abstract}%
   \vspace*{4pt}\setlength{\parskip}{0pt}\noindent%
   \it\ignorespaces%
}

\renewcommand\paragraph{\@startsection{paragraph}{4}{\z@}%
   {1.5ex \@plus .5ex \@minus .2ex}{-1em}{\normalfont\normalsize\bfseries}}
\g@addto@macro\normalsize{%
   \setlength\abovedisplayskip{6pt plus 2pt minus 3pt}%
   \setlength\belowdisplayskip{6pt plus 2pt minus 3pt}%
   \setlength\abovedisplayshortskip{0pt plus 2pt}%
   \setlength\belowdisplayshortskip{4pt plus 2pt minus 2pt}}
\makeatother

%% file: sec/0_abstract.tex
\begin{abstract}

Animation of human characters and control of humanoid robots both require generative models of interaction. Generated interactions should adhere to input instructions, scene context, social norms and physical plausibility. While recent work has made great progress in human motion generation, generation of interactions remains agnostic to scene context and person-specific instructions. To address this problem, we introduce \methodname{}, a model that jointly generates video and 3D motion for two interacting humans from an image and a caption. Individual prompts specify which human performs each action, while joint processing allows both motions and the video to inform each other. We further improve physical plausibility through post-training based on body contacts and penetration, and reduce motion jitter through smoothing during denoising. Experiments on Inter-X and unseen interactions show improved text alignment and motion quality over motion-only methods and two-stage baselines. Our approach also improves video consistency over the base video model and assigns actions to the intended humans more reliably. We will release code and models. 
\end{abstract}

%% file: sec/1_intro.tex
\section{Introduction}
\label{sec:intro}
When people shake hands, hug, or exchange an object, each person’s motion depends on the other’s. In animation, modeling this coordination helps two characters move in response to one another and make contact at the right time and place. 
The same principle applies in robotics, where a robot must adapt its movements to those of the person it approaches, greets, or assists.

Existing methods for human–human interaction (HHI) generation~\cite{intergen,in2in,timotion,text2interact,interact2ar} model this coordination by synthesizing the  motion of both participants conditioned on a text description. Yet the same interaction can require quite different movements depending on the scene. Two people seated side by side can hug by turning toward one another, while two people seated across a table may first need to stand and move around it. Both sequences fit the description “two people hug,” but without observing the participants and their surroundings, a model cannot tell which sequence fits the scene.

An image of participants and their surroundings can provide scene context missing from the interaction description. Given this image as the first frame, a video diffusion model could then be used to draw on learned motion priors and generate plausible scene-aware interactions. Using the resulting video for animation or robotics, however, would still require recovery of 3D human motion. While 3D human reconstruction has achieved significant progress~\cite{yang2026sam}, it remains challenging, especially under strong occlusions, as often happens during close contact. In this situation, a joint single-stage co-generation of video and corresponding 3D interactions would provide an interesting alternative to a two-stage generation--reconstruction approach.

Extending co-generation to two people requires control over who performs each action. A shared interaction caption provides no direct way to assign actions to individuals. Some methods accept participant-specific descriptions~\cite{in2in} but do not link them to particular people in the input image. Even with the roles assigned correctly, existing generators often struggle to bring the intended body regions into contact without penetration. In a handshake, the hands may stop short of each other, while in a hug, one person’s arm may pass through the other’s torso.

To address the above challenges, we introduce \textbf{\methodname{}}, a model for \underline{Ro}le-\underline{Co}ntrollable \underline{Co}-generation of video and 3D motion for two-person interactions. 
Given an image and a caption, \methodname{} generates a video of the interaction and a corresponding SMPL~\cite{smpl} motion sequence for each person (Figure~\ref{fig:teaser}). We adapt a pretrained video diffusion transformer to process both motion sequences alongside the video. By linking each person’s motion tokens to their initial pose in the image, RoCoCo lets the user direct each participant with a separate prompt or exchange their roles by swapping the prompts. The prompts specify who performs each action, while joint generation allows the model to coordinate how the two people move given their relative positions and surroundings. We further improve physical plausibility through post-training that encourages contact between the intended body regions and discourages excessive penetration.

Experiments on Inter-X and on new interactions with real and generated input images show that jointly modeling human appearance and 3D motion benefits both outputs. Compared with existing HHI methods and two-stage baselines, \methodname{} generates more realistic 3D motions that better match the interaction caption and exhibit less penetration between the two bodies. For video generation, it improves consistency over the base video model and assigns requested actions to the intended people more reliably. In summary, we make the following three contributions.
\begin{itemize}
    \item We introduce \methodname{}, the first method to jointly generate a video of a two-person interaction and the corresponding 3D motion of each participant. 
    \item We give users individual control over each person in the image by linking each participant's motion tokens to their initial pose.
    \item We improve physical plausibility through post-training that favors contact between the intended body regions while limiting penetration. 
    
\end{itemize}

%% file: sec/2_relatedworks.tex
\section{Related Work}
\label{sec:related_work}

\begin{figure*}[!t]
\centering
\includegraphics[width=\linewidth]{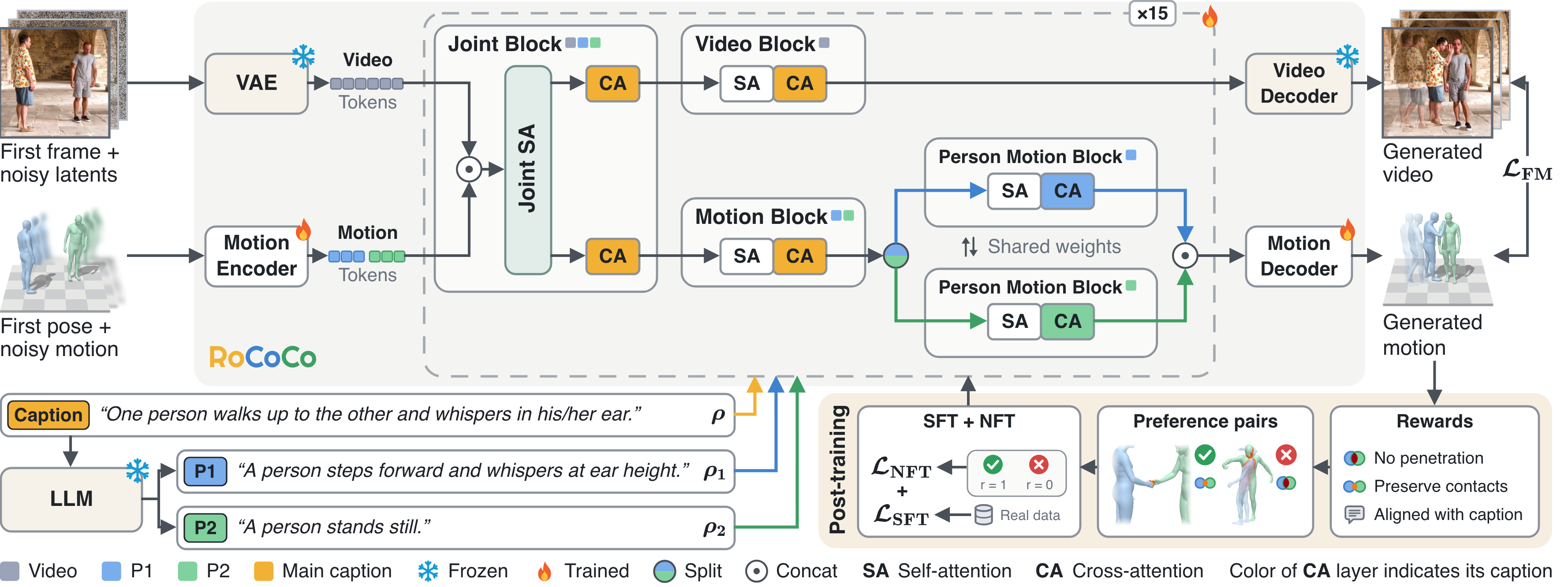}
\caption{\textbf{Overview of \methodname{}.} Starting from the first frame and the initial poses, the video tokens and the motion tokens of both people interact through joint self-attention in each of the 15 blocks. An LLM splits the caption into per-person captions, which condition the Person Motion Blocks shared by both people. In post-training, generated motions are labeled by contact and penetration rewards and used for the NFT loss, together with the SFT loss on real data.}
\label{fig:rococo}
\vspace{-10pt}
\end{figure*}

\paragraph{HHI generation.} 
Text-conditioned single-person motion generation has been extensively studied through diffusion-based~\cite{MDM,MotionDiffuse,MLD,MotionLCM,physmodpo}, autoregressive~\cite{t2m-gpt}, and masked modeling approaches~\cite{MoMask}. 
Extending this work to two-person generation additionally requires coordination and contact. InterGen~\cite{intergen} generates two-person motions with weight-sharing diffusion denoisers, while InterMask~\cite{intermask} jointly predicts masked motion tokens for both participants. TIMotion~\cite{timotion} models causal temporal dependencies and evolving interaction roles, while Text2Interact~\cite{text2interact} combines synthesized interaction data with word-level text conditioning. Interact2Ar~\cite{interact2ar} incorporates detailed hand motion for expressive interactions, and in2IN~\cite{in2in} supports participant-specific action descriptions. These methods generate 3D motion without videos and rely on relatively small training datasets covering a limited range of human interactions.\vspace{-.2cm}

\paragraph{Motion-controlled human video generation.}
A common way to control human motion in video diffusion models is to condition generation on an explicit pose sequence. Early approaches use 2D keypoints~\cite{disco,followyourpose}, while later work improves appearance preservation and temporal consistency~\cite{animateanyone,magicanimate,mimicmotion,stableanimator}. Other approaches incorporate richer 3D guidance~\cite{champ,RealisDance} or combine human and camera control~\cite{humanvid,uni3c}. For multiple interacting people, Structural Video Diffusion~\cite{MultiHumanVid} and DanceTogether~\cite{DanceTogether} preserve each person's appearance and associate them with the correct pose sequence. These methods rely on provided motion without jointly adapting it to the target scene, so movement errors and motion–scene inconsistencies can propagate to the generated video.
Our joint motion–video formulation allows motion and interaction quality to be explicitly optimized during training.\vspace{-.2cm}

\paragraph{Video and motion co-generation.} Jointly generating video and auxiliary signals can improve visual quality and cross-modal consistency. Examples include RGB--depth video generation~\cite{Voyager}, video generation with jointly predicted optical flow~\cite{VideoJAM}, and co-generation of video and camera trajectories~\cite{RaysAsPixels}. Similar principles appear in audio--video synthesis~\cite{MM-Diffusion,MMDisCo,UniAVGen} and video--action generation~\cite{VideoVLA,CosmosPolicy,DreamZero,VAG}.

Recent approaches jointly generate human motion and video~\cite{comovi,echomotion,unimo,world2motion}, with some works focusing on hand--object interactions~\cite{svimo} and articulated assets~\cite{animax,jca}. RecCAR~\cite{reccar} strengthens the weak influence of motion on video through reciprocal attention regularization. However, joint motion--video generation for two people with explicit role control remains largely unexplored. To address this gap, our model extends EchoMotion~\cite{echomotion} to two-person interactions with explicit control over each participant’s role.

%% file: sec/3_methodology.tex
\section{Method}
\label{sec:method}

Given a prompt $\rho$ describing an interaction, a first video frame, and the corresponding 3D poses of two humans, \methodname{} jointly generates a video and two motion sequences. The initial poses can be obtained from the first frame using off-the-shelf models. To assign each action to its intended human, we derive individual prompts $\rho_1,\rho_2$ describing their respective motions, and apply them through dedicated layers for role control. We first describe the video--motion architecture and its inputs in Section~\ref{sec:joint}, then explain how we obtain and use the individual prompts in Section~\ref{sec:person}. Section~\ref{sec:training} details the training data and objectives, and Section~\ref{sec:post-training} describes our post-training strategy to improve physical realism. Figure~\ref{fig:rococo} presents an overview of our method.

\subsection{Video--motion co-generation}
\label{sec:joint}
Our goal is to generate a video depicting the same interaction as the two 3D motion sequences. To do so, a video branch should use information about body motion, while a motion branch should account for the visual context. We enable this exchange through shared self-attention as in MMDiT~\cite{mmdit}. At the same time, video synthesis requires modeling appearance and scene details, whereas motion generation requires modeling body dynamics. Therefore, our architecture combines a \emph{Joint Block} for information exchange with separate \emph{Video} and \emph{Motion Blocks} for refinement within each modality.

We represent each human motion as a sequence of SMPL parameters~\cite{smpl}. Together with the first video frame, the two initial SMPL poses form the conditioning $y$, specifying the appearance and initial configuration of the humans. Let $z_0=(z_0^v,z_0^1,z_0^2)$ denote a clean training example, where $z_0^v$ is the video representation obtained with a frozen VAE and $z_0^p$ is the SMPL sequence of human $p\in\{1,2\}$. The video branch operates on tokens obtained from the video latents. A Motion Encoder maps the SMPL sequences to tokens, which are concatenated so that the motion branch processes both humans together.

We use flow matching~\cite{flowmatching} to learn the generation of these representations from noise. For each training example, we sample one timestep $t\in[0,1]$ for the video and both motion sequences. The timestep is shared, while the Gaussian noise is sampled independently for each representation:
\begin{equation}
\label{eq:flow}
z_t=(1-t)z_0+t\epsilon,\quad u=\epsilon-z_0,\quad\epsilon\sim\mathcal N(0,I).
\end{equation}
Here, $\epsilon=(\epsilon^v,\epsilon^1,\epsilon^2)$ collects the three noise samples, and $u$ is the target flow velocity. The denoising network $F_\theta$ predicts the corresponding velocities, conditioned on the initial observations and the main and individual prompts:
\begin{equation}
\label{eq:predict}
(\hat u^v,\hat u^1,\hat u^2)=F_\theta(z_t,t;y,\rho,\rho_1,\rho_2).
\end{equation}
Prompts are encoded by a frozen text encoder $\mathcal T$ before conditioning the corresponding blocks. At inference, we integrate the predicted field from $t=1$ to $t=0$, with $y$ fixed. 

\paragraph{Joint and modality-specific blocks.}
To capture an interaction, attention must relate the motion of each human to both the video and the other human. As shown in Figure~\ref{fig:rococo}, we implement this within each DiT block $\ell$ through a Joint Block followed by modality-specific blocks. Let $h_v^\ell,h_1^\ell,h_2^\ell$ denote the video and human features entering DiT block $\ell$. The motion features are:
\begin{equation}
\label{eq:concat}
h_m^\ell=[h_1^\ell;h_2^\ell],
\end{equation}
where $[\,\cdot\,;\,\cdot\,]$ denotes concatenation along the token dimension.

In Joint Block $\ell$, we compute queries, keys, and values separately from $h_v^\ell$ and $h_m^\ell$, following MMDiT. We denote them by $Q_v^\ell,K_v^\ell,V_v^\ell$ and $Q_m^\ell,K_m^\ell,V_m^\ell$, respectively. The motion projections are shared by both humans. We then concatenate the projected sequences to compute joint self-attention, applying MVS-RoPE~\cite{echomotion} to the queries and keys to align video and motion temporal coordinates:
\begin{equation}
\label{eq:joint}
\bar h^\ell=\operatorname{softmax}\!\left(\frac{[Q_v^\ell;Q_m^\ell][K_v^\ell;K_m^\ell]^\top}{\sqrt d}\right)[V_v^\ell;V_m^\ell],
\end{equation}
where $\bar h^\ell$ contains the updated video and motion features, $d$ is the attention-head dimension, and softmax is applied row-wise. This operation lets each motion token attend to the video and to the tokens of both humans.

Joint Block $\ell$ splits $\bar h^\ell$ into video and motion features and applies independent cross-attention to the encoding $\mathcal T(\rho)$ of the main prompt. Video Block $\ell$ and Motion Block $\ell$ then apply self-attention within their respective modalities, followed by separate cross-attention to the same $\mathcal T(\rho)$. Video Block $\ell$ outputs $h_v^{\ell+1}$. Motion Block $\ell$ outputs $\widetilde h_1^\ell,\widetilde h_2^\ell$, which we further process with the Person Motion Blocks described next. After the final DiT block, the output modules map the features to the velocities in Eq.~\eqref{eq:predict}.

\subsection{Person-specific conditioning}
\label{sec:person}
The individual prompts should distinguish the roles of the two humans while preserving the interaction described by $\rho$. For instance, when one human approaches another who remains still, the two motion sequences should follow different instructions. We associate each instruction with its intended human by conditioning only that human's motion features on the corresponding individual prompt.

We obtain these prompts by decomposing $\rho$ with an LLM, as illustrated in Figure~\ref{fig:rococo}:
\begin{equation}
\label{eq:captions}
(\rho_1,\rho_2)=\operatorname{LLM}(\rho).
\end{equation}
We associate $\rho_p$ with the same human as the motion sequence $z_0^p$ and its initial pose in $y$. All three prompts are encoded by $\mathcal T$. The main prompt conditions the joint, video, and motion blocks at every depth $\ell$, while the individual prompts condition the corresponding person motion blocks.

\paragraph{Person motion blocks.}
Individual control should account for the interaction already established between the two humans. We therefore apply this conditioning after Motion Block $\ell$, when $\widetilde h_1^\ell,\widetilde h_2^\ell$ already contain information from joint video--motion and two-human processing. We split these features and apply a \emph{person motion block} $\mathcal B_{\mathrm{person}}^\ell$ separately to each human, with shared parameters:
\begin{equation}
\label{eq:person}
h_p^{\ell+1}=\mathcal B_{\mathrm{person}}^\ell(\widetilde h_p^\ell,t;\mathcal T(\rho_p)),\quad p\in\{1,2\}.
\end{equation}
Each application performs self-attention over one human's tokens and cross-attention to $\mathcal T(\rho_p)$. The shared weights let the same block model either human's motion, while the individual prompts specify their actions. We concatenate the outputs as $h_m^{\ell+1}=[h_1^{\ell+1};h_2^{\ell+1}]$ before DiT block $\ell+1$. This allows the individual updates to influence both modalities through subsequent joint attention.

\subsection{Training}
\label{sec:training}

\paragraph{Training data.}

Training \methodname{} requires videos paired with the 3D motions of both humans and a prompt describing their interaction. We construct these pairs using Inter-X~\cite{interx}, which provides captured interactions with SMPL-X parameters~\cite{smplx} and textual descriptions. We render the 3D motions with diverse backgrounds and human textures. In this way, we vary the visual appearance while preserving the correspondence between the video and the underlying 3D motion. The first rendered frame and initial poses provide $y$. Since motion data with two humans is limited, we also support training on single-human video--motion data. To do so, we assign each example to a randomly selected human index $p\in\{1,2\}$, placing its motion, video, and caption together at that index. The main prompt and the other human's prompt are left empty. 

The main and individual prompts describe overlapping actions, so always providing them together could allow the model to rely on one conditioning path and ignore the others. We therefore use \emph{caption dropout} to train with different subsets of textual conditions. For two-human examples, we randomly drop the main and individual prompts before text encoding. For single-human examples, we apply caption dropout to the available individual prompt, while keeping the other prompts empty.

\paragraph{Training objective.}
We supervise the velocity predictions using the targets from Eq.~\eqref{eq:flow}. Single-human examples provide only one motion target; hence, we compute motion supervision only for the humans present in each example. Let $\mathcal P=\{1,2\}$ for two-human examples and $\mathcal P=\{p\}$ for single-human examples. We average over $\mathcal P$ to keep the contribution of motion supervision comparable across both settings:
\begin{equation}
\label{eq:fm}
\mathcal L_{\mathrm{FM}}=\mathbb E\!\Bigl[\operatorname{MSE}(\hat u^v,u^v)+\frac{\lambda_m}{|\mathcal P|}\sum_{p\in\mathcal P}\operatorname{MSE}(\hat u^p,u^p)\Bigr].
\end{equation}
The expectation is over training examples, timesteps, Gaussian noise, caption dropout, and random human-index assignment.

While this loss supervises the two outputs, it does not directly require agreement between the video--motion correspondences learned in each attention direction. We therefore regularize the cross-modal logits before the softmax in Eq.~\eqref{eq:joint} using RecCAR~\cite{reccar}. We average the regularizer over the selected Joint Blocks $\ell$, attention heads, and motion tokens of the humans present. The final objective is:
\begin{equation}
\label{eq:total}
\mathcal L_{\mathrm{total}}=\mathcal L_{\mathrm{FM}}+\lambda_R\mathcal L_{\mathrm{RecCAR}},
\end{equation}
where $\lambda_m$ and $\lambda_R$ weight motion supervision and correspondence regularization. We train the DiT blocks, Motion Encoder, and Motion Decoder, keeping the video VAE, the LLM, and the text encoder frozen.

\subsection{Post-training and test-time optimization}
\label{sec:post-training}

\paragraph{Physical plausibility post-training.}
Generated two-person interactions may contain penetrating bodies, reducing physical realism and limiting motion transferability. We therefore add an offline post-training stage that combines geometric preferences on generated interactions with supervised training on real motion–video pairs.

For post-training, we sample the base model with several random seeds conditioned on Inter-X training captions and reconstruct both participants' SMPL-X meshes in each frame. Vertices within $2$\,cm of the other body are marked as contact, and we measure the maximum inter-body penetration depth per frame. A clip is labeled positive ($z^+\in\mathcal{D}^+$) when its contact fraction reaches at least half the median for real examples of the same action, contact involves the appropriate body parts (e.g.,\ hand-to-hand contact for a handshake), and penetration satisfies action-specific depth limits. Clips with insufficient contact, excessive penetration, or substantial text--motion mismatch are labeled negative ($z^-\in\mathcal{D}^-$); borderline cases are discarded. For supervised training, $\mathcal{D}_{\mathrm{real}}$ contains real Inter-X training takes that pass the same physical plausibility checks. The complete selection criteria are provided in \cref{app:postrain}.

To reduce computational costs, we use an offline adaptation of DiffusionNFT~\cite{diffusionnft}, generating and labeling clips once before optimization. Given a noisy clip $z_t$, condition $c$, and target velocity $u^\star$, the trainable predictor $u_\theta$ and the frozen reference $u_{\mathrm{ref}}$ are evaluated at $(z_t,t,c)$.

We define implicit positive and negative predictors:
\begin{equation}
    u_\theta^{+}=(1-\beta)u_{\mathrm{ref}}+\beta u_\theta,
    \qquad
    u_\theta^{-}=(1+\beta)u_{\mathrm{ref}}-\beta u_\theta.
    \label{eq:implicit_policies}
\end{equation}
Here, $\beta>0$ controls the displacement of the implicit predictors from the reference in opposite directions. We set $\beta=1$, giving $u_\theta^{+}=u_\theta$ and
$u_\theta^{-}=2u_{\mathrm{ref}}-u_\theta$.

The preference objective trains the corresponding implicit predictor toward the target velocity:
\begin{equation}
    \begin{aligned}
    \mathcal{L}_{\mathrm{NFT}}
    =\mathbb{E}_{\mathcal{D}^{+}\cup\mathcal{D}^{-},\,t,\epsilon}
    \big[&
        r\lVert u_\theta^{+}-u^\star\rVert^2\\
        &+(1-r)\lVert u_\theta^{-}-u^\star\rVert^2
    \big].
    \end{aligned}
    \label{eq:post_training_nft}
\end{equation}
Here, $r$ is the preference label: $r=1$ for positive clips
$z^+\in\mathcal{D}^{+}$ and $r=0$ for negative clips
$z^-\in\mathcal{D}^{-}$.

We additionally retain supervised flow matching on the filtered real recordings $\mathcal{D}_{\mathrm{real}}$:
\begin{equation}
    \mathcal{L}_{\mathrm{SFT}}
    =\mathbb{E}_{(z_0,c)\sim\mathcal{D}_{\mathrm{real}},\,t,\epsilon}
    \big[\lVert u_\theta-u^\star\rVert^2\big].
    \label{eq:post_training_sft}
\end{equation}
Averaging each loss over its corresponding samples, we minimize
\begin{equation}
    \mathcal{L}
    =\mathcal{L}_{\mathrm{SFT}}
    +\lambda_{\text{NFT}} \mathcal{L}_{\mathrm{NFT}}.
    \label{eq:post_training}
\end{equation}
We adapt the same layers as in base training and keep the reference model fixed. To prevent forgetting, we also follow~\cite{WiSEFT,RewardedSoups} and linearly interpolate between the weights of the model trained with \cref{eq:post_training} and a simpler version trained with SFT only. More details are in \cref{app:postrain}.\looseness=-1

\begin{table*}[!t]
\centering
\small
\setlength{\tabcolsep}{4pt}
\caption{\textbf{Two-person motion generation} on all 200 test samples. \methodname{} achieves the best text alignment, the lowest penetration and the lowest FID. \textbf{Bold} and \underline{underlined} values are the best and second-best results. $^{*}$Retrained on our processed Inter-X data. $^{\dagger}$Interact2Ar$^{*}$ with our in-sampler smoothing. $^{\ddagger}$Computed on the 100 in-distribution samples only, against their Inter-X recordings.}
\begin{tabular}{@{}l cccc cc cc@{}}
\toprule
& \multicolumn{4}{c}{Text alignment} & \multicolumn{2}{c}{Physical metrics} & \multicolumn{2}{c}{Realism$^{\ddagger}$} \\
\cmidrule(lr){2-5}\cmidrule(lr){6-7}\cmidrule(l){8-9}
Method & R@1 $\uparrow$ & R@2 $\uparrow$ & R@3 $\uparrow$ & MM Dist $\downarrow$ & Pen.\ \% $\downarrow$ & Jitter $\downarrow$ & FID $\downarrow$ & FID$_{cd}$ $\downarrow$ \\
\midrule
InterGen~\cite{intergen}                   & 0.149 & 0.273 & 0.378 & 5.221 & 1.440 & 3.964 & 3.899 & 17.435 \\ % intergen, liang2024intergen
in2IN~\cite{in2in}                      & 0.156 & 0.277 & 0.368 & 5.340 & 1.601 & 9.514 & 4.397 & 9.403 \\ % in2in (InterHuman weights, caption + one text per person), ruizponce2024in2in
TIMotion~\cite{timotion}                   & 0.140 & 0.241 & 0.328 & 5.864 & 0.915 & 14.012 & 13.291 & 7.931 \\ % timotion, wang2025timotion
Text2Interact~\cite{text2interact}              & 0.171 & 0.297 & 0.396 & 5.159 & 1.037 & 5.278 & 4.021 & 9.956 \\ % text2interact, wu2026text2interact
Interact2Ar~\cite{interact2ar}                & 0.197 & 0.312 & 0.400 & 5.130 & 0.606 & 4.111  & 7.813 & \underline{5.053} \\ % interact2ar (released), ruizponce2026interact2ar
Interact2Ar$^{*}$          & 0.232 & 0.357 & 0.459 & 4.858 & 0.593 & 3.105 & 9.044 & 6.651 \\ % interact2ar_ours (retrained), ruizponce2026interact2ar
Interact2Ar$^{\dagger}$    & 0.233 & 0.357 & 0.459 & 4.865 & 0.591 & \textbf{2.458} & 9.163 & 6.655 \\ % interact2ar_ours_smooth (retrained + in-sampler smoothing: Gaussian of 0.5 frame on the clean-motion prediction at the last 4 of its 10 denoising steps = RoCoCo's today_s05), ruizponce2026interact2ar
\midrule
Wan2.2~\cite{wan22}$\mapsto$PromptHMR~\cite{prompthmr} & 0.202 & 0.337 & 0.439 & 5.215 & 1.365 & 4.093 & 6.574 & 17.054 \\ % wan22_phmr_interx, wan2025 + wang2025prompthmr
\midrule
RoCoCo w/o post-training              & \textbf{0.246} & \textbf{0.389} & \textbf{0.488} & \underline{4.536} & \underline{0.478} & 2.690 & \underline{1.642} & \textbf{4.977} \\ 
RoCoCo                             & \underline{0.238} & \underline{0.386} & \underline{0.485} & \textbf{4.502} & \textbf{0.399} & \underline{2.586} & \textbf{1.234} & 7.413 \\ 
\bottomrule
\end{tabular}
\label{tab:motion}
\vspace{-6pt}
\end{table*}

\begin{figure*}[h!]
    \centering
    \includegraphics[width=\linewidth]{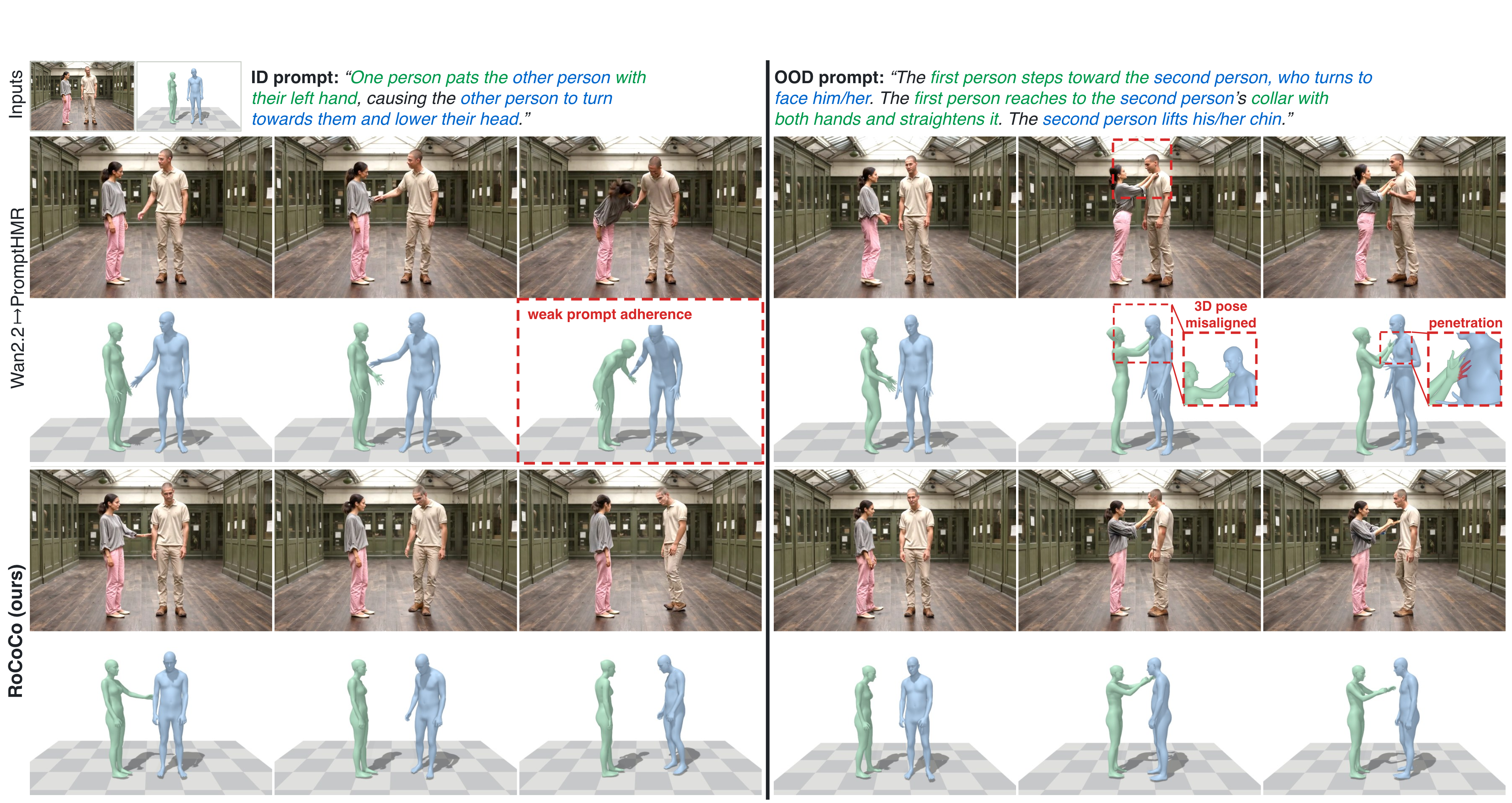}
    \caption{\textbf{Qualitative comparison} on an in-distribution (left) and an out-of-distribution (right) caption with the same input frames (top left). For each method, we show the video and the 3D motion from the video's camera. For \methodname{}, 3D motion colors match the colored parts of the caption. Wan2.2$\mapsto$PromptHMR has no ability to control the roles explicitly: in the ID example both people bend although the prompt specifies only one person (left), and the right hand of the green person enters the other's body or misaligns with the video (right, zoomed in, red). \methodname{} follows both captions and produces cleaner motion. More qualitative results are provided in \cref{app:more_results} and as videos on our project page.}
    \label{fig:main_qualitative}
\vspace{-10pt}
\end{figure*}
\paragraph{In-sampler smoothing.}
Sensor noise in captured training motions can introduce jitter into generated sequences. We therefore smooth the motion of each human $p\in\{1,2\}$ inside the sampler. From Eq.~\eqref{eq:flow}, the prediction $\hat u^p$ gives an estimate $z_t^p-t\,\hat u^p$ of the clean sequence. During the last $K$ sampling steps, we apply a temporal filter  and integrate the resulting velocity instead of $\hat u^p$:
\begin{equation}
\label{eq:smooth}
\tilde u^p=\frac{z_t^p-G_s*\bigl(z_t^p-t\,\hat u^p\bigr)}{t},
\end{equation}
where $G_s*$ denotes Gaussian temporal convolution with standard deviation $s$ frames. We keep the initial poses in $y$ fixed and leave the video velocity $\hat u^v$ unchanged, generating video jointly with the smoothed motion.\looseness=-1

%% file: sec/4_experiments.tex
\section{Experiments}
\label{sec:experiments}

\subsection{Experimental setup}
\label{sec:exp_setup}

\paragraph{Training data.}
Inter-X~\cite{interx} contains two-person motion capture across 40 interaction categories without video. We render SMPL~\cite{smpl} bodies with BEDLAM~\cite{bedlam} and ATLAS~\cite{texdreamer} textures over PolyHaven~\cite{polyhaven} HDRI backgrounds. Following EchoMotion~\cite{echomotion}, motion is expressed in the camera's frame, which keeps it aligned with the video. To improve physical plausibility, we preprocess Inter-X by jointly optimizing both participants’ poses to reduce penetration while preserving contact. Training uses 8,994 Inter-X clips (81 frames at 16 fps) and 2,250 single-person Motion-X++~\cite{motion-x++} clips. Qwen3-VL-32B~\cite{qwen3-vl} generates per-person Inter-X captions and rewrites Motion-X++ captions to describe only body motion. More information can be found in \cref{app:data_processing}.

\begin{table}[t!]
  \centering
  \caption{\textbf{Video quality} on all 200 test samples against the two-stage baselines, in \%. \methodname{} achieves the highest subject consistency, background consistency, motion smoothness and aesthetic quality. $^{\dagger}$Retrained on our processed data and with our in-sampler smoothing.}
  \resizebox{\columnwidth}{!}{%
  \begin{tabular}{@{}l ccccc@{}}
    \toprule
    Method & SC $\uparrow$ & BC $\uparrow$ & MS $\uparrow$ & AQ $\uparrow$ & IQ $\uparrow$ \\
    \midrule
    Interact2Ar$^{\dagger}$~\cite{interact2ar}$\mapsto$Wan2.2~\cite{wan22} & \underline{95.72} & 93.04 & 99.31 & 57.24 & \underline{74.04} \\ 
    Wan2.2~\cite{wan22} & 95.46 & \underline{93.64} & \underline{99.42} & \underline{57.31} & \textbf{74.20} \\ 
    \midrule
    RoCoCo                                       & \textbf{96.73} & \textbf{95.18} & \textbf{99.53} & \textbf{57.37} & 73.74 \\ 
    \bottomrule
  \end{tabular}}
  \label{tab:video}
\end{table}

\vspace{-7px}
\paragraph{Evaluation.} Evaluating multimodal generation is costly. Hence, we construct a test set of 200 clips, similar to ~\cite{echomotion, unimo}. We randomly select 100 in-distribution (ID) captions from the Inter-X test set and 100 out-of-distribution (OOD) captions from a pool generated by Claude Opus 5.5~\cite{claude-opus55}. FLUX 3 Klein~\cite{flux3} generates initial frames from neutral-pose renders of Inter-X test sequences to avoid role bias. Twenty OOD samples instead use real Unsplash~\cite{unsplash} photos. Initial poses are given by PromptHMR~\cite{prompthmr}.

\begin{figure}[h]
  \centering
   \includegraphics[width=\linewidth]{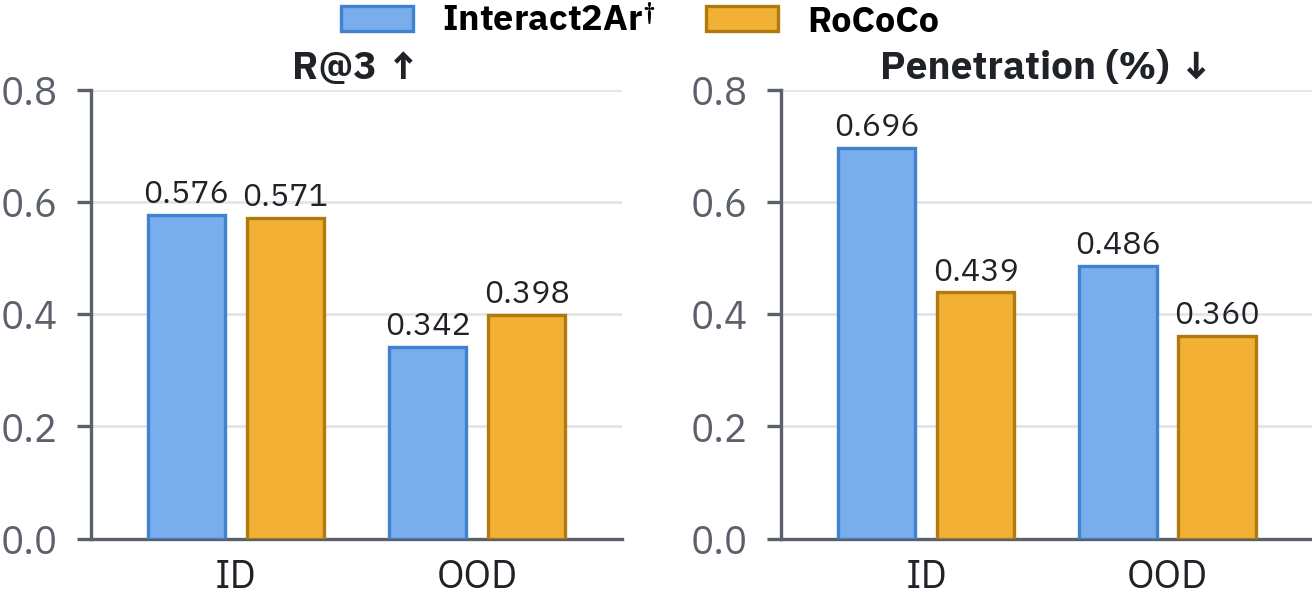}

   \caption{\textbf{In-distribution (ID) and out-of-distribution (OOD) captions.} Interact2Ar$^{\dagger}$ and \methodname{} reach the similar R@3 on ID captions, while on OOD captions \methodname{} is better aligned with the text. \methodname{} demonstrates lower penetration \% on both distributions. $^{\dagger}$Retrained on our processed Inter-X data with applied smoothing.}
   \label{fig:id_ood_bplot}
\vspace{-8pt}
\end{figure}

\paragraph{Metrics.} We use Interact2Ar's~\cite{interact2ar} two-person motion evaluator and report R-precision, MM Dist, and FID following~\cite{humanml3d}. Interaction quality is measured by penetration rate (Pen.\ \%) following InterDance~\cite{interdance} and inter-person distance FID$_{cd}$ following Duolando~\cite{duolando}. FID and FID$_{cd}$ compare ID samples with the corresponding Inter-X recordings. We evaluate motion smoothness by jitter following WHAM~\cite{wham}. Following CoMoVi~\cite{comovi}, we assess video quality using five VBench~\cite{vbench} metrics: subject consistency (SC), background consistency (BC), motion smoothness (MS), aesthetic quality (AQ), and imaging quality (IQ). Role accuracy (Acc.) is the share of clips where text–motion retrieval matches each person to their own caption rather than the other's. VLM accuracy (VLM acc.) uses GPT-6~Astra~\cite{gpt6astra} to judge the role assignment in rendered motions.\looseness=-1

\paragraph{Baselines.}
Since existing methods do not jointly generate video and motion for two people, we construct two-stage baselines: Wan2.2~\cite{wan22}$\mapsto$PromptHMR~\cite{prompthmr} generates video and then estimates motion, while Interact2Ar$^{\dagger}$$\mapsto$Wan2.2 renders generated motion using skeleton-guided video generation. For a fair comparison and better quality, we retrain Interact2Ar~\cite{interact2ar} on our data (Interact2Ar$^{*}$) and additionally apply our in-sampler smoothing (Interact2Ar$^{\dagger}$; see \cref{app:baselines}). Motion-only baselines include InterGen~\cite{intergen}, in2IN~\cite{in2in}, TIMotion~\cite{timotion}, Text2Interact~\cite{text2interact}, and Interact2Ar~\cite{interact2ar}. For role control, we compare with in2IN~\cite{in2in} using interaction and per-person captions, and Wan2.2$\mapsto$PromptHMR using the two per-person captions merged into one prompt.

\paragraph{Implementation details.} 

We build \methodname{} on a Wan2.2-5B backbone. We start from the released EchoMotion~\cite{echomotion} weights to initialize the Video Block, Motion Block and Person Motion Block, and train LoRA~\cite{lora} of rank 256 (1.67B of 11.7B parameters). We train for 3,000 iterations with batch size 16 and AdamW with a learning rate of $10^{-4}$, which takes 30 hours on 16 AMD MI210 GPUs. More details about the implementation can be found in \cref{app:implementation}.

%% file: sec/5_results.tex
\subsection{Results}
\label{sec:results}

\begin{table}[!t]
\centering
\caption{\textbf{Role control accuracy} in \%, on the 100 in-distribution (ID), the 100 out-of-distribution (OOD) and all 200 test samples. A sample is correct when each person performs their own per-person caption, judged by a text--motion retrieval model (Acc.) or a vision-language model (VLM acc.). \methodname{} achieves the highest VLM accuracy overall and the highest accuracy on ID samples under both judges. GT motion denotes the ID Inter-X recordings, as an upper bound.}
\resizebox{\columnwidth}{!}{%
\begin{tabular}{@{}l ccc ccc@{}}
\toprule
& \multicolumn{3}{c}{Acc.\ $\uparrow$} & \multicolumn{3}{c}{VLM acc.\ $\uparrow$} \\
\cmidrule(lr){2-4}\cmidrule(l){5-7}
Method & ID & OOD & All & ID & OOD & All \\

\midrule
Inter-X~\cite{interx} GT motion                                    & 95.0 & -- & -- & 93.0 & -- & -- \\ 
\midrule
in2IN~\cite{in2in}                                & 54.0 & \textbf{63.0} & \underline{58.5} & 53.0 & 51.0 & 52.0 \\ 
Wan2.2~\cite{wan22}$\mapsto$PromptHMR~\cite{prompthmr} & \underline{70.0} & \textbf{63.0} & \textbf{66.5} & \underline{69.0} & \textbf{68.0} & \underline{68.5} \\ 
\midrule
RoCoCo                                       & \textbf{73.0} & \underline{60.0} & \textbf{66.5} & \textbf{77.0} & \underline{66.0} & \textbf{71.5} \\
\bottomrule
\end{tabular}}
\label{tab:roles}
\end{table}

\begin{figure}[t!]
  \centering
   \includegraphics[width=\linewidth]{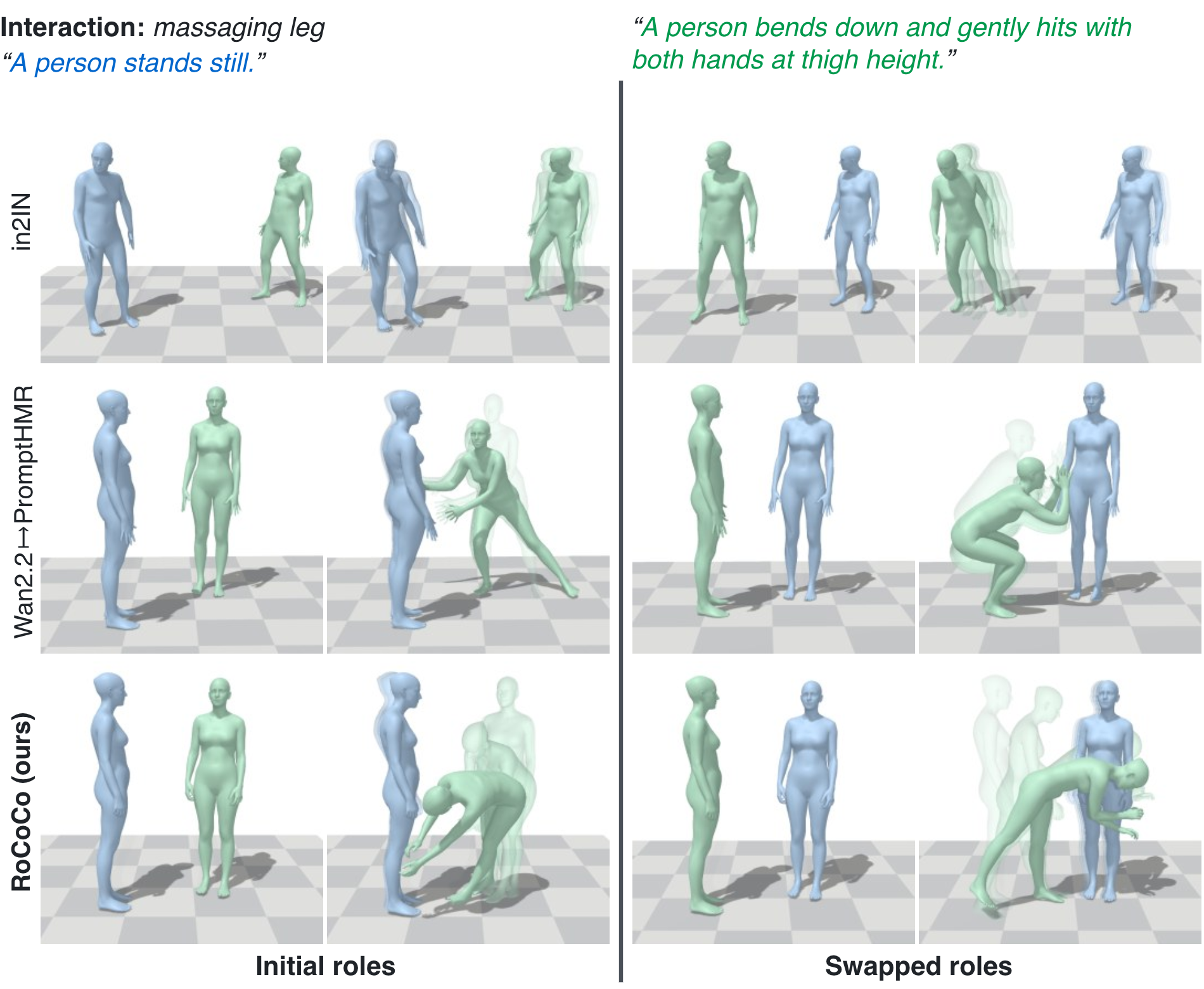}

   \caption{\textbf{Role swapping.} Each method receives the per-person captions in the same initial and swapped orders, and each caption keeps its color. in2IN keeps both people almost static, and Wan2.2$\mapsto$PromptHMR turns the bend into a sideways lunge in the original order. \methodname{} makes the person given the bending caption move towards the other's leg in both orders. Faded bodies show earlier frames.}
   \label{fig:role_swap}
\vspace{-10pt}
\end{figure}

\begin{table*}[t!]
\centering
\caption{\textbf{Ablation study} on the 100 in-distribution test samples, with 41-frame variants trained for 3,000 iterations. Removing the Person Motion Blocks makes the interactions less realistic (FID$_{cd}$) and in-sampler smoothing reduces jitter. Without Person Motion Blocks there are no per-person captions, so role accuracy does not apply.}
\resizebox{\textwidth}{!}{%
\begin{tabular}{@{}l cccc ccccc cc@{}}
\toprule
& \multicolumn{4}{c}{Motion} & \multicolumn{5}{c}{VBench} & \multicolumn{2}{c}{Role control} \\
\cmidrule(lr){2-5}\cmidrule(lr){6-10}\cmidrule(l){11-12}
Variant & R@1 $\uparrow$ & FID $\downarrow$ & FID$_{cd}$ $\downarrow$ & Jitter $\downarrow$
  & SC $\uparrow$ & BC $\uparrow$ & MS $\uparrow$ & AQ $\uparrow$ & IQ $\uparrow$
  & Acc.\ $\uparrow$ & VLM acc.\ $\uparrow$ \\
\midrule
w/o Person Motion Blocks & \textbf{0.281} & \textbf{1.332} & 4.400 & 4.189
  & 97.25 & 95.66 & \underline{99.50} & \underline{57.46} & \underline{74.48} & -- & -- \\
w/o in-sampler smoothing & \underline{0.280} & \underline{3.927} & \underline{3.040} & \underline{3.651}
  & \underline{97.28} & \textbf{95.83} & \textbf{99.52} & 57.42 & \textbf{74.49} & \textbf{79.0} & \textbf{66.0} \\
\midrule
RoCoCo                   & 0.277 & 3.946 & \textbf{2.983} & \textbf{2.249}
  & \textbf{97.29} & \underline{95.81} & \textbf{99.52} & \textbf{57.67} & 74.47 & \underline{78.0} & \textbf{66.0} \\
\bottomrule
\end{tabular}}
\label{tab:ablation}
\end{table*}

\paragraph{Two-person co-generation.}

We separately evaluate against baselines for motion and video generation. On two-person motion generation, \methodname{} outperforms all baselines, as shown in Table~\ref{tab:motion}. We obtain the best text alignment, the lowest penetration, and an FID about one third that of the next best method. Our in-sampler smoothing is effective, as \methodname{} ranks second in jitter and the same smoothing lowers the jitter of Interact2Ar$^{*}$ from 3.11 to 2.46, denoted as Interact2Ar$^{\dagger}$ in Table~\ref{tab:motion}. Note how the two-stage baselines accumulate the errors of their two models, advocating for co-generation. Wan2.2$\mapsto$PromptHMR yields penetration rate more than three times as much as \methodname{}, and its distance distributions are among the least realistic of all methods (FID$_{cd}$). Figure~\ref{fig:main_qualitative} shows a failure of prompt adherence. Another example with an OOD caption shows the weakness of PromptHMR for pose estimation resulting in misalignment and one person's hand entering the other's chest. \methodname{} follows both prompts better with physical plausibility as two modalities inform each other. \cref{app:more_results} shows more examples. Interact2Ar$^{\dagger}$$\mapsto$Wan2.2 carries the motion errors of Interact2Ar$^{\dagger}$ into its video.

\paragraph{Video quality.}

Co-generation with 3D motion also improves videos as shown in Table~\ref{tab:video}. \methodname{} has the highest subject consistency, background consistency, motion smoothness and aesthetic quality, with imaging quality on par. Wan2.2$\mapsto$PromptHMR shares our video backbone, advocating for the gain coming from joint training with the motion. Additionally, note that although our training videos are synthetic renders, RoCoCo generalizes to photorealistic and real input images.

\paragraph{Out-of-distribution motions.}
One advantage of co-generation is using the video prior features, which helps interpret the instructions beyond the training data. Figure~\ref{fig:id_ood_bplot} splits the comparison with Interact2Ar$^{\dagger}$, the strongest motion-only baseline, into ID and OOD prompts. Both reach a similar R@3 on ID prompts, but on OOD prompts Interact2Ar$^{\dagger}$ drops to 0.34 while \methodname{} drops only to 0.40 R@3 (Figure~\ref{fig:id_ood_bplot}, left). We attribute this drop to the small size of 3D interaction datasets, on which motion-only models overfit. Instead, \methodname{} exploits the video priors to generalize and to render motions that are not included in the training set. Importantly, generalization performance also transfers to physical plausibility, as \methodname{} penetrates less on both splits (Figure~\ref{fig:id_ood_bplot}, right).

\paragraph{Role control.}

Table~\ref{tab:roles} compares role control against in2IN with the same captions as our model, and Wan2.2$\mapsto$PromptHMR, prompted with ``left person''/``right person'' role descriptions. Under both judges, \methodname{} ranks first overall, significantly leading on ID prompts with comparable performance on OOD. Visually, exchanging the per-person captions in \methodname{} correctly swaps the roles. In Figure~\ref{fig:role_swap}, in2IN shows two actors almost static, even though explicit per-person captions were provided, and Wan2.2$\mapsto$PromptHMR turns the bend into a sideways lunge with the initial roles. \methodname{} makes the person given the massaging caption bend to the other person's leg in both orders.

%% file: sec/6_ablation.tex
\subsection{Ablation study}
\label{sec:ablation}

In Table~\ref{tab:ablation} we ablate the effects of the Person Motion Blocks and test-time smoothing. We train each variant for 3,000 iterations on 41-frame sequences and keep everything else unchanged. In-sampler smoothing is ablated during inference only. Without Person Motion Blocks the model receives no per-person captions, so role accuracy does not apply. Additionally, we show the post-training ablation in Table~\ref{tab:motion}. More ablations are provided in \cref{app:more_ablations}.

\paragraph{Post-training.}
The last two rows of Table~\ref{tab:motion} isolate the effect of post-training. It lowers penetration, jitter and FID, while text alignment stays on par. Penetration drops similarly on ID and OOD prompts, by 15\% and 18\%, respectively. Since we aim to reduce penetration in the generated motions, post-training increases the distance-based metric FID$_{cd}$. More ablations on post-training are presented in \cref{app:more_ablations}.

\paragraph{Effect of Person Motion Blocks.}
Removing the Person Motion Blocks raises FID$_{cd}$ to 4.40. Hence, besides enabling role control, refining each person with their own caption makes human interactions more realistic.

\paragraph{Effect of in-sampler smoothing.}
Smoothing lowers jitter from 3.65 to 2.25 and leaves the other metrics nearly unchanged, as it does for Interact2Ar$^{*}$ in Table~\ref{tab:motion}. While the improvement is noticeable, the already good jitter performance highlights the quality of our learned representation.

%% file: sec/7_conclusion.tex
\section{Conclusion}
\label{sec:conclusion}
We presented \methodname{}, which jointly generates video and 3D motion for two interacting humans from an image and text. Leveraging pretrained video priors, \methodname{} produces more realistic motion with less penetration than motion-only and two-stage baselines, with smaller text-alignment drops on unseen interactions. Per-person conditioning enables explicit role control: swapping prompts swaps who performs each action. Physics-aware post-training further reduces penetration. These results suggest that video priors can compensate for limited 3D interaction data, advancing visually grounded interaction models for character animation and human-aware robots.

\section*{LLM Usage Statement}
We used large language models (LLMs) and other generative AI tools for data processing, coding and ideation, and to review our writing. In data processing, Qwen3-VL-32B split each interaction caption into per-person captions, described each person's appearance in the rendered videos and rewrote the Motion-X++ captions. For the test set, Claude Opus 5.5 drafted the out-of-distribution captions and scene settings to generate the first frames. GPT-6 Astra served as the vision-language judge for role accuracy. For coding, Claude Code with Claude Opus models helped write and debug the training, evaluation, data processing and figure code. The authors ran and verified this code. For ideation, Claude and ChatGPT helped search related work and discuss design options and experiment plans, while the authors made all research decisions. The authors wrote the text, and LLMs only reviewed it for grammar and clarity. The authors take full responsibility for all content of this paper.

\section*{Acknowledgments}
This work was in part supported by the Institute of Information \& communications Technology Planning \& Evaluation (IITP) grant funded by the Korean government (MSIT) (No. RS-2024-00457882, National AI Research Lab Project).

%% file: sec/X_suppl.tex
\clearpage

\section*{Appendix}
\label{sec:suppl_overview}
This Appendix complements the main paper as follows. We first give the implementation details of \methodname{} (\cref{app:implementation}) and of post-training (\cref{app:postrain}), and describe how we process the training data and build the test set (\cref{app:data_processing}). We then define the metrics (\cref{app:metrics}) and the setup of every baseline (\cref{app:baselines}). \cref{app:more_results} reports the ID and OOD results separately, further two-stage baselines, the video-to-motion and motion-to-video tasks, and more qualitative comparisons, while \cref{app:more_ablations} extends the ablation study. Finally, we show applications to human--robot interaction (\cref{app:applications}), discuss limitations and future work (\cref{app:limitations}), and list the LLM prompts used in our data processing and evaluation pipelines (\cref{app:llm_prompts}).

\section{Implementation details}
\label{app:implementation}
\methodname{} inherits the architecture, motion representation, training tasks and sampler of EchoMotion~\cite{echomotion}, which builds on Wan2.2-TI2V-5B~\cite{wan22}. We describe only our changes below.

\paragraph{Two-person interaction representation.}
Each person is represented by an SMPL~\cite{smpl} body with 232 values per frame, namely the root orientation and the 23 joint rotations in the 6D representation (144 values), the root translation and its velocity (6), the positions of 24 joints (72) and 10 shape parameters. Both people share the Motion Encoder, the Motion Decoder and all motion projections, and their tokens are concatenated per frame. MVS-RoPE~\cite{echomotion} places the motion tokens of a frame on a diagonal of the spatial grid, and we extend this diagonal so that the tokens of the second person follow those of the first. We normalize the motion with statistics pooled over both people and all training clips.

\paragraph{Motion Encoder and Decoder.}
The Motion Encoder turns each frame of one person into 51 tokens: 24 for the rotations, 26 for the root translation, its velocity and the joint positions, and one for the shape. Each token type has its own encoder MLP and decoder head (Table~\ref{tab:motion_encdec}), and the scale and shift of a head are computed from the embedding of the timestep $t$.

\paragraph{Person Motion Blocks.}
There is one Person Motion Block after each of the 15 Motion Blocks. It follows the layer order of a Wan2.2 block, with self-attention, cross-attention and a feed-forward layer. The block is applied twice, once per person. Its self-attention covers the tokens of that person in all frames, and its cross-attention reads only that person's per-person caption, so neither application sees the other person or the interaction caption. The tokens keep the positions they have in the joint attention. Both applications share all weights, and the two outputs are put back in token order before the next Joint Block. Each block is initialized as a copy of the motion layers of its Joint Block, and we train it with LoRA adapters on its attention and feed-forward layers, as for the rest of the motion branch.

\begin{table}[t]
\centering
\small
\caption{\textbf{Motion Encoder and Decoder.} Each token type (rotation, position, shape) has its own branch with $n$ tokens of $c$ channels per person and frame, mapped to the transformer width $d=3072$. All weights are shared across frames and the two people.}
\begin{tabular}{@{}llcc@{}}
\toprule
& Layer & Input & Output \\
\midrule
Encoder & Linear & $n\times c$ & $n\times d$ \\
      & GELU   & $n\times d$ & $n\times d$ \\
      & Linear & $n\times d$ & $n\times d$ \\
\midrule
Decoder & LayerNorm & $n\times d$ & $n\times d$ \\
      & Scale and shift ($t$) & $n\times d$ & $n\times d$ \\
      & Linear & $n\times d$ & $n\times c$ \\
\midrule
\multicolumn{4}{@{}l}{Branches $(n, c)$: rotation $(24, 6)$, position $(26, 3)$, shape $(1, 10)$} \\
\bottomrule
\end{tabular}
\label{tab:motion_encdec}
\end{table}

\paragraph{First frame and initial poses.}
The conditioning $y$ of Eq.~\eqref{eq:predict} of the main paper enters the network as clean tokens. As in the image-to-video mode of Wan2.2, we replace the first latent frame of the noisy video with the latent of the given frame and set its timestep to $t=0$. We do the same for the initial poses of both people and for their body shapes in all frames, and exclude these tokens from the loss. Since each motion slot, i.e., one of the two human indices $p \in \{1, 2\}$ of the main paper, starts from the pose of one person in the image, the per-person caption given to a slot controls that person.

\paragraph{Training.}
We train on three tasks, namely joint generation, motion-to-video and video-to-motion, and draw them with probabilities 0.6, 0.2 and 0.2. Joint generation and motion-to-video always receive the first frame, while joint generation and video-to-motion always receive the initial poses and shapes. Besides the standard caption and condition dropout for classifier-free guidance, we replace the interaction caption with the empty text in half of the joint-generation samples and keep the per-person captions. The roles then have to come from the Person Motion Blocks. A single-person clip occupies a random slot with an empty interaction caption, and the other slot holds zeros that are given clean and receive no loss. We train LoRA~\cite{lora} adapters on all attention and feed-forward layers, together with the Motion Encoder and the Motion Decoder, i.e., 1.67B of the 11.67B parameters. RecCAR~\cite{reccar} acts on the 6th and 7th of the 15 Joint Blocks in joint generation of two-person clips. We chose these two blocks by inspecting the cross-modal attention maps and selecting the blocks in which the two modalities are most strongly correlated.

\paragraph{Inference.}
Given a first frame and an interaction caption, Qwen3-VL-32B~\cite{qwen3-vl} produces the per-person captions, and PromptHMR~\cite{prompthmr} estimates the initial poses and shapes of both people. The user assigns each per-person caption to one person, which places it in the Person Motion Block of that person's slot. We sample with DPM-Solver++~\cite{dpmsolver++} and classifier-free guidance~\cite{cfg} with all captions against none, using scale 5 for the video and 3 for the motion. The remaining settings are listed in Table~\ref{tab:hyper}.

\begin{table}[t!]
\centering
\small
\caption{\textbf{Hyperparameters.} Training and inference settings of \methodname{}.}
\begin{tabular}{@{}ll@{}}
\toprule
Parameter & Value \\
\midrule
Video & 81 frames, 16\,fps, $1280\times704$ \\
LoRA & rank 256 \\
Caption dropout & 0.1 \\
Condition dropout & 0.1 each for motion, video, all \\
Loss weights & $\lambda_m=1$, $\lambda_R=0.01$ \\
Optimizer & AdamW, $\beta=(0.9,0.999)$ \\
Learning rate & $10^{-4}$, cosine to $10^{-5}$ \\
Weight decay & $10^{-3}$, none on LoRA \\
Gradient clipping & 1.0 \\
EMA decay & 0.999 \\
Iterations / batch size & 3,000 / 16 \\
Hardware & 16 AMD MI210 GPUs, 30\,h \\
Sampling steps & 50 \\
In-sampler smoothing & $s=0.5$, last $K=20$ steps \\
\bottomrule
\end{tabular}
\label{tab:hyper}
\end{table}

\section{Post-training details}
\label{app:postrain}

\paragraph{Generated clips.}
We sample the base model (EMA weights after 3,000 iterations, 50-step sampler) on the captions and conditioning $y$ of Inter-X~\cite{interx} training examples, with several random seeds per prompt. All clips have 81 frames. We label 2,645 clips from the 13 contact actions in Table~\ref{tab:app_depth}. For the geometry, we pose the SMPL-X~\cite{smplx} meshes of both people in every frame with the generated body pose and a fixed mean hand pose, since the model does not generate hand motion.

\paragraph{Measurements.}
A vertex is in contact if it lies inside the other body or within 2\,cm of its surface, and a contact frame has at least one such vertex. The depth of a frame is the depth of its deepest vertex inside the other body. Over a range of frames, we summarize penetration by the p90 depth, i.e., the 90th percentile of the depth over the contact frames, and by the depth of the deepest frame. Both have per-action limits (Table~\ref{tab:app_depth}), which are larger for actions with broad body contact.

\paragraph{Intended contact.}
To check that the right body parts touch, we assign each vertex to the joint with the largest skinning weight and group the joints into ten parts, with left and right merged: head, shoulders, torso, pelvis, upper arms, forearms, hands, thighs, shins and feet. A part touches in a frame if at least three of its vertices are in contact. The expected parts come from clean real examples that pass the checks of Table~\ref{tab:app_checks} on the whole clip with all contact frames counted. The two people often play different roles, for example, one gives a shoulder massage and the other receives it, and the person order in Inter-X does not distinguish them. For each action, we therefore align the two people of every clean example to the action's mean body-part profile, which defines the two roles. The key parts of a role are the parts that touch in at least 50\% of the role's contact frames, or the most frequent part if none does. A frame has intended contact when both people touch with key parts of their roles, for example, hand to hand in a handshake. Other parts may touch as well. A generated clip is scored under the role assignment that fits it better. Generated clips and $\mathcal{D}_{\mathrm{real}}$ are then checked with intended contact: the contact check counts intended-contact frames, both in the clip and in the clean takes that set its threshold.

\begin{table}[t]
\centering
\caption{\textbf{Depth limits per action.} Actions involving broader body contact are assigned larger thresholds.}
\label{tab:app_depth}
\small
\setlength{\tabcolsep}{4pt}
\renewcommand{\arraystretch}{1.15}
\begin{tabular}{@{} p{0.50\columnwidth} r r @{}}
\toprule
 & p90 depth & Deepest frame \\
Actions & (mm) & (mm) \\
\midrule
\raggedright touch head & 10.0 & 15.0 \\
\addlinespace[2pt]
\raggedright handshake, high-five, hand wrestling & 15.0 & 22.5 \\
\addlinespace[2pt]
\raggedright slap, massage shoulders, pat on cheek & 20.0 & 30.0 \\
\addlinespace[2pt]
\raggedright hug, push, sit on leg, support with hand, carry / lift, help up & 30.0 & 45.0 \\
\bottomrule
\end{tabular}
\end{table}

\begin{table}[t]
\centering
\caption{\textbf{Plausibility checks.} A clip passes a check on a range of frames under the listed condition.}
\label{tab:app_checks}
\small
\begin{tabular}{lp{0.68\linewidth}}
\toprule
Check & Passes when \\
\midrule
Contact & contact frames make up at least 5\% of the frames and at least half the median share in the clean real takes of the action \\
Penetration & p90 depth and deepest frame within the limits of the action (Table~\ref{tab:app_depth}) \\
Timing & first contact before 80\% of the clip; for high-five and slap, also not in the first 10\% \\
\bottomrule
\end{tabular}
\end{table}

\paragraph{Labels.}
Table~\ref{tab:app_labels} lists the labels. For positives, we raise the p90 limit by 6\%. We accept clips that pass all checks on the first half of the clip, with the contact threshold taken from the first halves of the real takes, if the whole clip has no severe penetration, i.e., its p90 depth and deepest frame stay within twice their limits.

\begin{table}[t]
\centering
\caption{\textbf{Positive and negative generated clips.} Conditions apply to the whole clip unless noted otherwise. Negative counts correspond to the final $\mathcal{D}^{-}$ after caption filtering and balancing.}
\label{tab:app_labels}
\small
\setlength{\tabcolsep}{3.5pt}
\renewcommand{\arraystretch}{1.12}
\begin{tabular}{@{} l p{0.19\columnwidth} p{0.53\columnwidth} r @{}}
\toprule
Label & Category & Condition & Clips \\
\midrule
Positive & --- & Passes all whole-clip checks, with p90 $\times 1.06$ & 113 \\
\addlinespace[3pt]
\midrule
Negative & little contact & Intended and overall contact both below contact thresholds & 729 \\
\addlinespace[3pt]
Negative & wrong parts & Sufficient overall contact, too little intended contact; p90 depth or deepest frame above limit & 216 \\
\addlinespace[3pt]
Negative & penetration  & Sufficient intended contact; p90 depth or deepest frame above twice limit, or timing fails & 656 \\
\addlinespace[3pt]
Negative & caption only & Caption-far, otherwise unused & 92 \\
\bottomrule
\end{tabular}
\end{table}

\paragraph{Caption check and balancing.}
We score every clip with the Interact2Ar text--motion evaluator~\cite{interact2ar}. The score of a clip is the distance between the embeddings of its two-person motion and of its caption, and we compare it with the score of the real example under the same caption. A clip is \textit{caption-far} when its distance to the caption exceeds that of the real take by more than 0.47. Caption-far clips that are not positive become negatives. This applies to 1,016 clips, 92 of which were not used before. We keep all caption-far clips. In takes with a caption-far clip, we drop the other negatives, and in the remaining takes we keep all but 32 of the geometric negatives, so that caption-far clips make up 60\% of $\mathcal{D}^{-}$. The final $\mathcal{D}^{+}$ has 113 clips from 85 takes, and $\mathcal{D}^{-}$ has 1,693 clips from 599 takes. Since R-precision, MM Dist and FID use the same evaluator, they are not fully independent of this selection, whereas Pen.~\%, jitter and FID$_{cd}$ are.

\paragraph{Real data.}
$\mathcal{D}_{\mathrm{real}}$ contains 1,255 Inter-X training takes cut to the same 81 frames. A take is kept if the 81 frames lie inside the recording, it passes the checks of Table~\ref{tab:app_checks} on the whole clip, and its caption score is at most $Q_3+1.5\,\mathrm{IQR}$ over the real takes of its action. We also drop three kinds of takes. Nearly static examples are those in which the fastest joint of both people moves slower than 0.10\,m/s in at least half of the frames. Inter-X stores a few motions twice under different ids, and we keep one copy of each. Finally, we drop jerky takes. Since jerk grows with speed, we fit, per action, a line between the log mean jerk and the log mean joint speed of the real takes, and drop examples whose mean jerk is more than 1.5 times the fitted value. All three sets cover the 13 actions of Table~\ref{tab:app_depth}, and none contains a take of our test set or of the Inter-X test and validation splits.

\paragraph{Objective.}
The reference $u_{\mathrm{ref}}$ is the base model that generated $\mathcal{D}^{+}$ and $\mathcal{D}^{-}$. With $\beta=1$, the implicit predictors become $u_\theta^{+}=u_\theta$ and $u_\theta^{-}=2u_{\mathrm{ref}}-u_\theta$, and the full post-training objective reads
\begin{equation}
    \begin{aligned}
    \mathcal{L}={}&\mathcal{L}_{\mathrm{SFT}} +\lambda_{\mathrm{NFT}}\,\mathbb{E}_{\mathcal{D}^{+}\cup\mathcal{D}^{-},\,t,\epsilon}\big[r\lVert u_\theta-u^\star\rVert^2\\
    &\qquad+(1-r)\lVert 2u_{\mathrm{ref}}-u_\theta-u^\star\rVert^2\big],
    \end{aligned}
    \label{eq:app_posttrain_full}
\end{equation}
with $\lambda_{\mathrm{NFT}}=2$. We also add $\lambda_R\mathcal{L}_{\mathrm{RecCAR}}$ with $\lambda_R=0.01$ as in base training, applied to the real clips only. Positive clips thus receive the standard flow-matching loss, while the negative term pushes $u_\theta$ away from the target of the negative clip. The preference label is computed from the motion but applies to the whole clip, so the video error of a generated clip carries the same label as its motion error. In all terms, the video and motion errors are summed with equal weights.

\paragraph{Training setup.}
Table~\ref{tab:app_posttrain_settings} lists the settings of the two models used for the weight interpolation. Both start from the base model and update the same parameters as base training. The NFT model runs for 200 iterations.

\begin{table}[t]
\centering
\caption{\textbf{Post-training configurations} for the NFT and SFT-only models used in weight interpolation.}
\label{tab:app_posttrain_settings}
\small
\setlength{\tabcolsep}{6pt}
\renewcommand{\arraystretch}{1.12}
\begin{tabular}{@{}lll@{}}
\toprule
Setting & NFT & SFT only \\
\midrule
Video LoRA & rank 256 (645M) & rank 256 (645M) \\
Motion LoRA & rank 256 (974M) & rank 256 (974M) \\
\addlinespace
Clips per step & 4 pos., 14 neg., 14 real & 16 real \\
Loss weights & $\lambda_{\mathrm{NFT}} = 2$, $\lambda_{R} = 0.01$ & $\lambda_{R} = 0.01$ \\
Timestep $t$ & $\mathcal{U}[0, 1]$ & $\mathcal{U}[0, 1]$ \\
\addlinespace
Optimizer & AdamW & AdamW \\
Learning rate & $3 \times 10^{-5}$ & $3 \times 10^{-5}$ \\
Gradient clip & $1.0$ & $1.0$ \\
Training steps & $200$ & $200$ \\
\bottomrule
\end{tabular}
\end{table}

\paragraph{Weight interpolation.}
The final model interpolates the weights of the NFT and SFT-only models with equal weights,
\begin{equation}
\theta=0.5\,\theta_{\mathrm{NFT}}+0.5\,\theta_{\mathrm{SFT}}.
\end{equation}
Other interpolation weights are compared in \cref{app:more_ablations}.

\section{Data processing}
\label{app:data_processing}

\begin{figure*}[t]
  \centering
  \subcaptionbox{Data pipeline\label{fig:data:pipeline}}{%
    \includegraphics[height=0.28\textwidth]{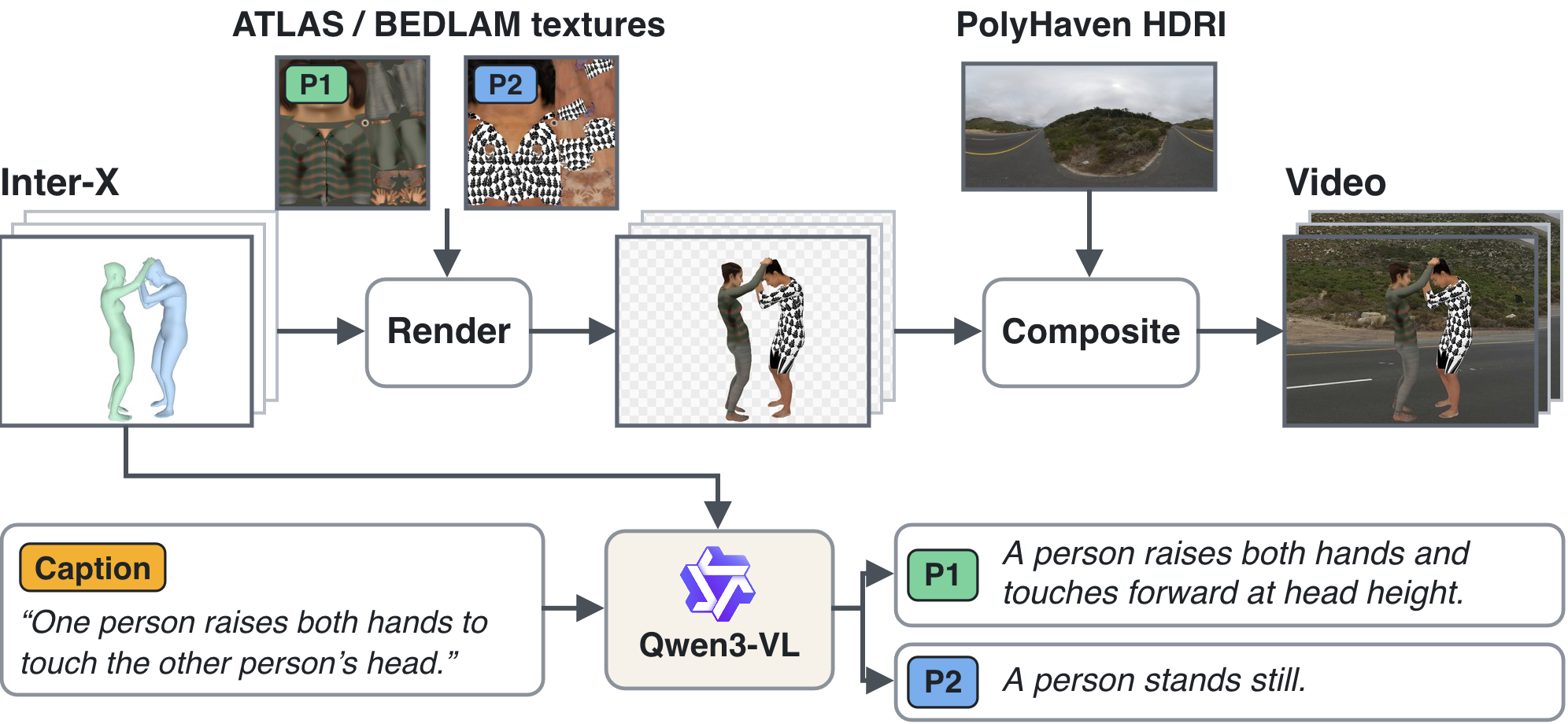}}%
  \hfill
  \subcaptionbox{Training examples\label{fig:data:examples}}{%
    \includegraphics[height=0.28\textwidth]{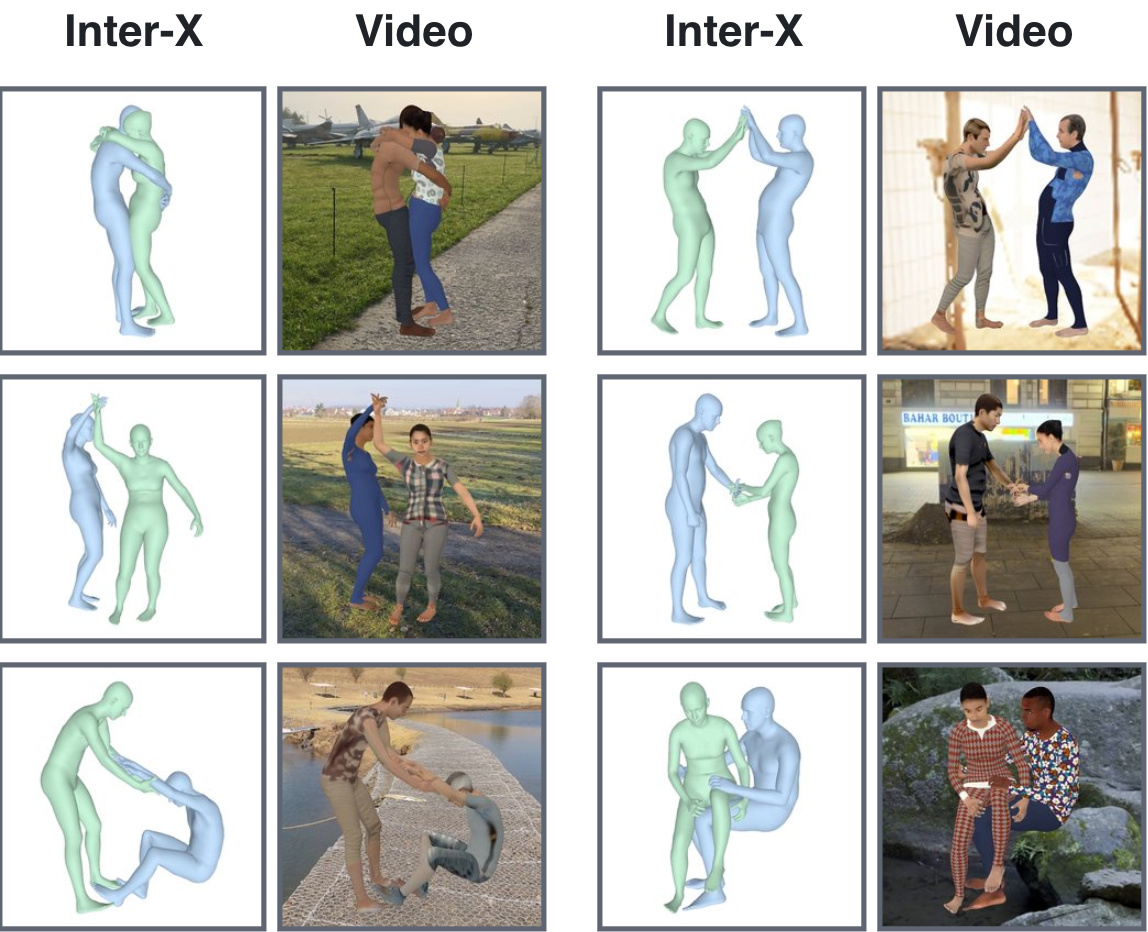}}
  \caption{\textbf{Training data.} (a) We render each Inter-X clip with one ATLAS or BEDLAM texture per person over a PolyHaven background, and Qwen3-VL-32B splits the caption into per-person captions. (b) Six training clips, each shown as its motion and its rendered video at the same frame.}
  \label{fig:data:render}
\end{figure*}

\paragraph{Pre-processing Inter-X motions.}
We convert the SMPL-X fits of Inter-X~\cite{interx} to our SMPL motion representation (\cref{app:implementation}), with one fixed hand pose. All clips have 81 frames at 16\,fps. From recordings longer than 5\,s, we keep the window with the most movement and contact. Shorter recordings are slowed down to no less than 0.8 of their speed and, if needed, padded with calm motion of the same two actors from another take. Recordings under 4\,s are dropped.

Inter-X fits each person separately, so the two bodies often intersect. We remove this overlap while keeping the contacts by optimizing per-frame offsets of each person's root translation, root orientation and joint rotations, with shapes fixed. The offsets minimize
\begin{equation}
  E = 3\,E_{\mathrm{pen}} + 10^3\,E_{\mathrm{con}} + 10^2\,E_{\mathrm{stay}} + 10^4\,E_{\mathrm{smooth}},
  \label{eq:data:objective}
\end{equation}
where, for one person in frame $n$,
\begin{equation}
  E_{\mathrm{pen}} = \sum_{i} \max\bigl(0,\ -s_i - \epsilon\bigr),
  \label{eq:data:pen}
\end{equation}
\begin{equation}
  E_{\mathrm{con}} = \sum_{r \in \mathcal{C}} \max\bigl(0,\ d_r - \max(d^0_r,\ 0) - \epsilon\bigr)^2,
  \label{eq:data:con}
\end{equation}
\begin{equation}
  E_{\mathrm{stay}} = \frac{1}{V} \sum_{i} w_i \,\bigl\lVert \mathbf{x}_i - \mathbf{x}^0_i \bigr\rVert^2,
  \label{eq:data:stay}
\end{equation}
\begin{equation}
  E_{\mathrm{smooth}} = \frac{1}{55} \sum_{j} \bigl\lVert \boldsymbol{\delta}_j(n+1) - 2\,\boldsymbol{\delta}_j(n) + \boldsymbol{\delta}_j(n-1) \bigr\rVert^2.
  \label{eq:data:smooth}
\end{equation}
$s_i$ is the signed distance of vertex $i$ to the other body, negative inside, and $\epsilon = 2$\,mm. $d_r$ is the smallest signed distance of region $r$ to the other body and $d^0_r$ the same distance in the input motion, and $\mathcal{C}$ holds those of the 128 surface regions that are within 2\,cm of the other body before optimization, so contacts are kept. The 128 regions are obtained by dividing each of the 24 body parts of the SMPL-X surface into patches of similar area. $E_{\mathrm{stay}}$ keeps the $V = 10{,}475$ vertices $\mathbf{x}_i$ close to their input positions $\mathbf{x}^0_i$, with $w_i = 10$ on the feet and $1$ elsewhere, and $E_{\mathrm{smooth}}$ penalizes the acceleration of $\boldsymbol{\delta}_j$, the displacement of SMPL-X joint $j$ from its input position, so the motion keeps its own dynamics. $E_\text{smooth}$ is summed over frames and averaged over the two people, while the other terms are summed over both people and frames. We run Adam for 300 iterations with a learning rate of $2 \times 10^{-3}$ decaying linearly to zero. As Table~\ref{tab:data:overlap} shows, most overlaps deeper than 2\,cm disappear while 94.2\% of the contacts are kept.
\begin{table}[h]
  \centering
  \small
  \setlength{\tabcolsep}{4pt}
  \caption{\textbf{Overlap removal} on the 8,994 training clips. Overlap frames have one body inside the other deeper than the given depth, contact frames have the two surfaces within 2\,cm, and contacts kept is the share of contact regions still in contact. Most overlaps deeper than 2\,cm are removed while the contacts are kept.}
  \begin{tabular}{lcccc}
    \toprule
     & \multicolumn{2}{c}{Overlap frames (\%)} & Contact & Contacts kept \\
    \cmidrule(lr){2-3}
     & $>1$\,cm & $>2$\,cm & frames (\%) & (\%) \\
    \midrule
    Before & 27.6 & 21.4 & 36.9 & -- \\
    After & 13.5 & 4.8 & 37.0 & 94.2 \\
    \bottomrule
  \end{tabular}
  \label{tab:data:overlap}
\end{table}

The interaction caption is drawn at random from the three Inter-X captions for each sample. Qwen3-VL-32B~\cite{qwen3-vl} splits that caption into per-person captions (\cref{fig:prompt:split}) and checks the split. We use Qwen3-VL-32B further on 16 rendered frames to verify who performs which action (\cref{fig:prompt:check}). If roles are misaligned, we repeat these steps with different seeds until both outputs agree. As a result, we keep 8,994 training samples.

\paragraph{Rendering Inter-X videos.}
We render the SMPL-X bodies with textures over photographic backgrounds, as shown in \cref{fig:data:render}. In 4,988 of the 8,994 clips, at least one person wears a BEDLAM~\cite{bedlam} skin and clothing texture, and all other people wear one of 12,000 textures from ATLAS~\cite{texdreamer}. Textures always match the person's gender, and no ATLAS texture or BEDLAM skin and clothing pair is used twice. As backgrounds, we use 682 panoramas from PolyHaven~\cite{polyhaven}. They do not light the bodies, and no shadows are rendered. One static camera with a $45^\circ$ vertical field of view looks down at $10^\circ$ and shows the two people side by side, facing the camera. The motion is expressed in this camera's frame.

\paragraph{Pre-processing Motion-X++.}
From Motion-X++~\cite{motion-x++}, we keep clips of at least 4\,s whose caption describes one moving person, with landscape videos at least 480\,px high. Clips that are shorter than 5\,s are slowed down as for Inter-X. In a 5\,s window, the body must stay in the center and be 1.5 to 6\,m from the camera, similar to Inter-X. We select 2,250 such clips (Table~\ref{tab:data:motionx}). We move the motion into the camera frame as for Inter-X. The body is neutral with the fixed hand pose. Qwen3-VL-32B rewrites each caption into a description of the body's movement, which becomes its per-person caption (\cref{fig:prompt:motionx}).

\paragraph{Evaluation dataset.}
The 100 in-distribution samples are selected from Inter-X test sequences, with at most 4 per action. The two people move clearly differently in 90 of them, and both people are seated in the first frame of 7 of them. To avoid biasing the roles, we render a neutral start, in which each person keeps the recording's frame-0 position, facing and posture but takes an idle pose. FLUX 3 Klein~\cite{flux3} turns this render into a photograph, with outfits and places written by Claude Opus 5.5~\cite{claude-opus55}. The places are written without seeing the captions, so they do not suggest an action. For sitting people, we ensure that a sitting surface is provided.

The 100 out-of-distribution samples consist of 80 samples with generated first frames and 20 real photographs. The 80 generated samples have new interactions outside the 40 Inter-X categories, written by Claude Opus 5.5, and FLUX first frames that reuse the layout and camera of other Inter-X test sequences. The 20 real photographs come from Unsplash~\cite{unsplash}, with captions that continue what the people are doing. For all 200 samples, the per-person captions follow the split prompt of Qwen3-VL-32B (\cref{fig:prompt:split}), and PromptHMR~\cite{prompthmr} estimates the initial poses. We manually reviewed every caption and first frame.

\begin{table}[t]
  \centering
  \small
  \setlength{\tabcolsep}{4pt}
  \caption{\textbf{Motion-X++ clips} used for training, per subset.}
  \begin{tabular}{lr@{\hspace{18pt}}lr}
    \toprule
    Subset & Clips & Subset & Clips \\
    \midrule
    idea400 & 1,355 & music & 68 \\
    kungfu & 487 & animation & 66 \\
    perform & 189 & humman & 53 \\
    haa500 & 32 \\
    \bottomrule
  \end{tabular}
  \label{tab:data:motionx}
\end{table}

\section{Metrics}
\label{app:metrics}

\paragraph{Motion.}
Text alignment and realism use the two-person motion evaluator of Interact2Ar~\cite{interact2ar}, which embeds the joint positions of both people and the caption. Following HumanML3D~\cite{humanml3d}, R-precision ranks the caption in a batch of 32 randomly sampled captions, and MM Dist is the mean distance between the motion and caption embeddings. FID compares the motion embeddings of the 100 ID samples with those of the Inter-X recordings of the same clips. FID$_{cd}$~\cite{duolando} uses the same reference with Duolando's interaction feature, the mean over frames of the $10\times10$ distances between ten joints of one person and ten joints of the other. Penetration rate (Pen.\,\%) follows the definition of InterDance~\cite{interdance}, the share of body-mesh vertices that lie inside the other person. Jitter follows WHAM~\cite{wham} and is measured in units of $10\,\mathrm{m/s^3}$. For the baselines that output joint positions, the joint-based metrics use their own joints and Pen.\,\% uses a body rebuilt from their rotations (\cref{app:baselines}).

\paragraph{Video.}
Following CoMoVi~\cite{comovi}, we report five VBench~\cite{vbench} dimensions, subject consistency (SC), background consistency (BC), motion smoothness (MS), aesthetic quality (AQ) and imaging quality (IQ). SC and BC are the similarity of DINO~\cite{dino} and CLIP~\cite{clip} features across frames, MS measures how well a frame-interpolation model, AMT~\cite{amt}, reconstructs every second frame, and AQ and IQ are scored per frame by the LAION aesthetic predictor~\cite{laion} and MUSIQ~\cite{musiq}.

\paragraph{Role accuracy.}
Each test sample assigns one per-person caption to the left and one to the right person of the first frame. We draw this assignment once at random per sample and use it for every method. Generated people are identified by their position in the first frame. Since in2IN takes no image, its first output person receives the left caption and is placed on the left. For Acc., we embed the motion of each generated person and both per-person captions with a text--motion retrieval model. A sample is correct when the summed distance of the two people to their own captions is lower than with the captions exchanged. For VLM acc., we ask GPT-6 Astra~\cite{gpt6astra} to judge the generated motion. We draw both bodies as plain SMPL meshes in two colors in five frames and ask which colored person performs which caption, once for each caption order and each color assignment. A sample is correct only when all four answers are right. We use high reasoning effort and structured outputs, and give the prompt in \cref{fig:prompt:judge}. The 14 samples whose two per-person captions are identical count as correct for every method.

\paragraph{Retraining the text--motion role judge.}
The text--motion retrieval model released with HumanML3D~\cite{humanml3d} was trained on HumanML3D captions and cuts texts at 20 tokens, while 15\% of our per-person captions are longer. We therefore retrain it from scratch with its original architecture and recipe on the single-person data of our training set, the per-person motions and captions of the 8,994 Inter-X clips and the 2,250 Motion-X++ clips. This gives 20,238 motion--caption pairs, which HumanML3D's mirroring doubles. We raise the text limit to 76 tokens and train for 300 epochs with batch size 64. Each person's motion enters as HumanML3D features of its 22 body joints. Table~\ref{tab:judges} checks the judges on real motion, the Inter-X recordings of the 100 ID samples with their own per-person captions. The retrained model accepts 95\% of them, against 85\% for the released one, and we use it for Acc.\ in all tables.

\begin{table}[t]
\centering
\caption{\textbf{Role judges on real motion.} Role accuracy in \% on the Inter-X recordings of the 100 ID test samples, judged against their own per-person captions. The retrained text--motion model accepts the most real samples, and we use it for Acc.}
\begin{tabular}{@{}lc@{}}
\toprule
Judge & Accuracy $\uparrow$ \\
\midrule
Text--motion model, released & 85.0 \\
Text--motion model, retrained (Acc.) & \textbf{95.0} \\
GPT-6 Astra (VLM acc.) & 93.0 \\
\bottomrule
\end{tabular}
\label{tab:judges}
\end{table}

\section{Baselines}
\label{app:baselines}
All baselines are evaluated on the same 200 test samples as \methodname{}. Methods that take a first frame or initial poses receive the same image and the same PromptHMR~\cite{prompthmr} poses. 

\paragraph{HHI motion generation baselines.}
We run InterGen~\cite{intergen}, TIMotion~\cite{timotion}, Text2Interact~\cite{text2interact} and in2IN~\cite{in2in} with their released code and weights, and with the sampling settings of their code. These models take text only. We give them the interaction caption, and in2IN also receives the two per-person captions. They output joint positions and rotations in the InterHuman~\cite{intergen} format. The joint-based metrics use their own joints, and Pen.\,\% uses an SMPL-X body rebuilt from their rotations. TIMotion's two people often exchange places within a clip, which raises its jitter. The released Interact2Ar~\cite{interact2ar} can be conditioned on input poses, so it receives the initial poses through its first-frame option and generates 150 frames at 30\,fps with the settings of its evaluation code.

\paragraph{Retraining Interact2Ar.}
\label{app:i2a_retrain}
We retrain Interact2Ar, the state-of-the-art interaction model, on our data (Interact2Ar$^{*}$) so that it sees the same motions as \methodname{}. We use the official code and training recipe~\cite{interact2ar} unchanged. We train on the 8,994 processed Inter-X training clips of \methodname{}, with 81 frames at 16\,fps after our pose optimization, converted to Interact2Ar's data format. We keep Inter-X's original captions, from which training draws one at random as in the original code. We train from scratch on 4 AMD MI210 GPUs. At test time, Interact2Ar$^{*}$ receives the interaction caption and the initial poses through its first-frame option, generates 80 frames at 16\,fps, and uses classifier-free guidance of 2.5.

\paragraph{Interact2Ar$^{\dagger}$.}
We apply our in-sampler smoothing to Interact2Ar$^{*}$ with the same filter, a temporal Gaussian with $s=0.5$ frames on the predicted clean motion. \methodname{} smooths the last 20 of its 50 sampling steps. To keep the same fraction, Interact2Ar$^\dagger$ smooths the last 4 of its 10 steps. Interact2Ar generates 30-frame chunks one after another, so we filter each new chunk together with its short-term context frames, leave the long-term memory unchanged, and restore the context frames afterwards. The checkpoint, caption, initial poses, guidance and random seed are those of Interact2Ar$^{*}$, so the two rows differ only by the smoothing.

\paragraph{Wan2.2$\mapsto$PromptHMR.}
Wan2.2-TI2V-5B~\cite{wan22}, the video model that \methodname{} builds on, generates the video from the first frame and the interaction caption. We use its official sampling settings (50 steps, guidance 6, shift 5) and enforce a static camera through additional terms in the negative prompt for a fair comparison. It generates 121 frames at 24\,fps. PromptHMR then estimates both people in world coordinates with its video model and SLAM camera.

\paragraph{Interact2Ar$^{\dagger}$$\mapsto$Wan2.2.}
We draw the motion of Interact2Ar$^{\dagger}$ as a 2D skeleton video with body, hand and face keypoints, projected with the camera of the test sample. Wan2.2-Fun-5B-Control~\cite{videoxfun} is a controllable version of Wan2.2~\cite{wan22} that generates the video from this skeleton video, the first frame and the interaction caption, with its official settings (40 steps, guidance 6, shift 5). As for the previous baseline, we enforce a static camera through the negative prompt.

\paragraph{Role-control baselines.}
in2IN receives the interaction caption and the two per-person captions under the role assignment of \cref{app:metrics}, with the left person's caption on its first branch, and its first output person is placed on the left. Since all of our per-person captions start with \textit{``A person \ldots''}, for Wan2.2$\mapsto$PromptHMR we merge them into one prompt, \textit{``The left person \ldots, the right person \ldots''}, and identify the estimated people by their position in the first frame. \methodname{} receives the same assignment through its initial poses.

\paragraph{Other pose estimators.}
To test whether Wan2.2$\mapsto$PromptHMR depends on its pose estimator, we replace PromptHMR with CoMotion~\cite{comotion} and Human3R~\cite{human3r} on the same Wan2.2 videos. Both run with their released code, weights and demo settings. Human3R is a one-stage method, whereas PromptHMR combines several models. CoMotion takes camera intrinsics, so it receives the focal length of the test sample, whereas PromptHMR and Human3R use their own estimate. We align the outputs of CoMotion and Human3R to a floor plane fitted to the feet of both people. We run the same three estimators on the videos of \methodname{} and Wan2.2. Table~\ref{tab:pipelines} reports the motion metrics of all these rows, which we discuss in \cref{app:more_results}.

\paragraph{MiniMax-H3$\mapsto$PromptHMR.}
This baseline replaces Wan2.2 with the larger MiniMax-H3~\cite{minimaxh3} (33B parameters) and keeps the first frame, the interaction caption and PromptHMR unchanged. We run its released image-to-video weights with their native settings (40 steps, no classifier-free guidance), which gives 124 frames at 24\,fps and $1376\times768$ pixels. Its motion metrics are in Table~\ref{tab:pipelines} and its video quality in Table~\ref{tab:video_more}, both discussed in \cref{app:more_results}.

\begin{table*}[!t]
\centering
\small
\setlength{\tabcolsep}{4pt}
\caption{\textbf{Two-person motion generation on the 100 in-distribution samples.} \methodname{} achieves the best MM Dist, penetration, jitter and FID. FID and FID$_{cd}$ are computed against the Inter-X recordings of the same clips. $^{*}$Retrained on our processed Inter-X data. $^{\dagger}$Interact2Ar$^{*}$ with our in-sampler smoothing. \textbf{Bold} and \underline{underlined} values are the best and second-best results.}
\begin{tabular}{@{}l cccc cc cc@{}}
\toprule
& \multicolumn{4}{c}{Text alignment} & \multicolumn{2}{c}{Physical metrics} & \multicolumn{2}{c}{Realism} \\
\cmidrule(lr){2-5}\cmidrule(lr){6-7}\cmidrule(l){8-9}
Method & R@1 $\uparrow$ & R@2 $\uparrow$ & R@3 $\uparrow$ & MM Dist $\downarrow$ & Pen.\,\% $\downarrow$ & Jitter $\downarrow$ & FID $\downarrow$ & FID$_{cd}$ $\downarrow$ \\
\midrule
InterGen                             & 0.189 & 0.328 & 0.434 & 5.064 & 1.452 & 4.349 & 3.899 & 17.435 \\
in2IN                                   & 0.211 & 0.370 & 0.475 & 5.164 & 1.484 & 9.954 & 4.397 & 9.403 \\
TIMotion                             & 0.197 & 0.322 & 0.415 & 5.693 & 1.045 & 14.949 & 13.291 & 7.931 \\
Text2Interact                   & 0.225 & 0.370 & 0.463 & 4.964 & 1.069 & 5.783 & 4.021 & 9.956 \\
Interact2Ar                       & 0.264 & 0.427 & 0.525 & 4.848 & 0.910 & 4.341 & 7.813 & \underline{5.053} \\
Interact2Ar$^{*}$                                    & \underline{0.322} & 0.468 & \underline{0.575} & 4.358 & 0.699 & 3.361 & 9.044 & 6.651 \\
Interact2Ar$^{\dagger}$                              & \textbf{0.323} & 0.469 & \textbf{0.576} & 4.371 & 0.696 & 2.663 & 9.163 & 6.655 \\
\midrule
Wan2.2$\mapsto$PromptHMR & 0.250 & 0.402 & 0.506 & 5.106 & 2.022 & 3.850 & 6.574 & 17.054 \\
\midrule
RoCoCo w/o post-training                             & 0.313 & \underline{0.470} & 0.560 & \underline{4.248} & \underline{0.516} & \underline{2.461} & \underline{1.642} & \textbf{4.977} \\
RoCoCo                                               & 0.299 & \textbf{0.472} & 0.571 & \textbf{4.156} & \textbf{0.439} & \textbf{2.406} & \textbf{1.234} & 7.413 \\
\bottomrule
\end{tabular}
\label{tab:motion_id}
\end{table*}

\begin{table*}[!t]
\centering
\small
\setlength{\tabcolsep}{4pt}
\caption{\textbf{Two-person motion generation on the 100 out-of-distribution samples.} Both variants of \methodname{} lead on all text-alignment metrics. These captions have no recordings, so FID and FID$_{cd}$ are not computed. $^{*}$Retrained on our processed Inter-X data. $^{\dagger}$Interact2Ar$^{*}$ with our in-sampler smoothing.}
\begin{tabular}{@{}l cccc cc@{}}
\toprule
& \multicolumn{4}{c}{Text alignment} & \multicolumn{2}{c}{Physical metrics} \\
\cmidrule(lr){2-5}\cmidrule(l){6-7}
Method & R@1 $\uparrow$ & R@2 $\uparrow$ & R@3 $\uparrow$ & MM Dist $\downarrow$ & Pen.\,\% $\downarrow$ & Jitter $\downarrow$ \\
\midrule
InterGen                             & 0.108 & 0.217 & 0.321 & 5.378 & 1.428 & 3.580 \\
in2IN                                   & 0.102 & 0.185 & 0.261 & 5.517 & 1.718 & 9.074 \\
TIMotion                             & 0.082 & 0.159 & 0.242 & 6.035 & 0.786 & 13.075 \\
Text2Interact                   & 0.118 & 0.224 & 0.330 & 5.354 & 1.005 & 4.773 \\
Interact2Ar                       & 0.129 & 0.197 & 0.274 & 5.413 & \textbf{0.302} & 3.880 \\
Interact2Ar$^{*}$                                    & 0.142 & 0.246 & 0.343 & 5.357 & 0.488 & 2.849 \\
Interact2Ar$^{\dagger}$                              & 0.143 & 0.245 & 0.342 & 5.359 & 0.486 & \textbf{2.253} \\
\midrule
Wan2.2$\mapsto$PromptHMR & 0.154 & 0.272 & 0.371 & 5.325 & 0.708 & 4.336 \\
\midrule
RoCoCo w/o post-training                             & \textbf{0.180} & \textbf{0.309} & \textbf{0.417} & \textbf{4.823} & 0.439 & 2.918 \\
RoCoCo                                               & \underline{0.176} & \underline{0.301} & \underline{0.398} & \underline{4.848} & \underline{0.360} & \underline{2.765} \\
\bottomrule
\end{tabular}
\label{tab:motion_ood}
\end{table*}

\paragraph{\methodname{} on other tasks.}
\methodname{} is trained on video-to-motion and motion-to-video in addition to joint generation (\cref{app:implementation}), so it can replace either stage of a two-stage baseline. For video-to-motion, it receives the Wan2.2 video and the initial poses and shapes, without any caption, and generates the motion of both people. Table~\ref{tab:v2m} compares it with the pose estimators. For motion-to-video, it receives the motion of Interact2Ar$^{\dagger}$ in all frames, the first frame, the interaction caption and the per-person captions, and generates the video. Wan2.2 in Interact2Ar$^{\dagger}$$\mapsto$Wan2.2 receives the same motion as a skeleton video, with the same first frame and interaction caption. Both tasks use 50 sampling steps as in joint generation, without in-sampler smoothing.

\begin{figure}[t!]
  \centering
   \includegraphics[width=\linewidth]{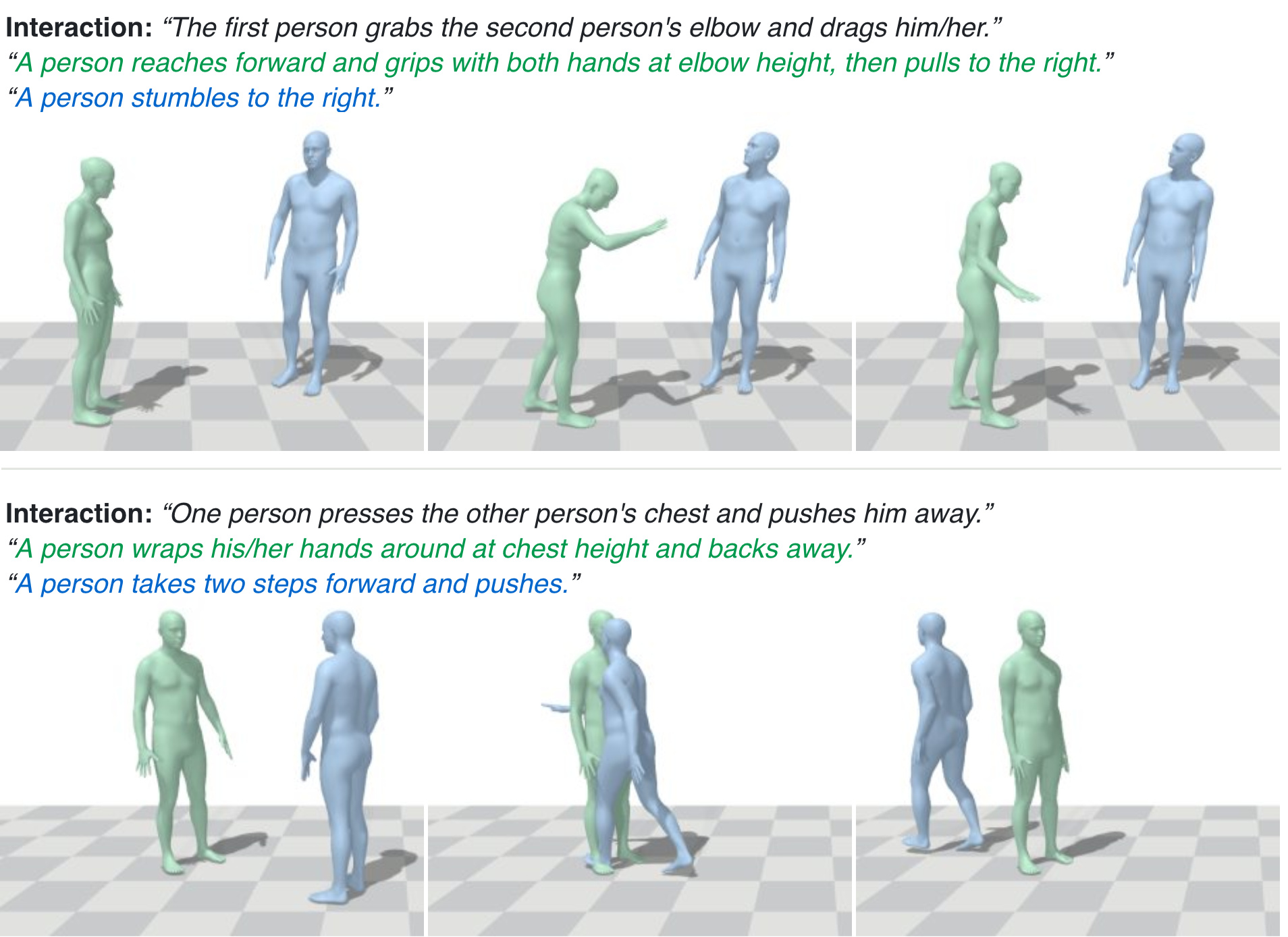}
   \caption{\textbf{Single-person model with per-person captions.} DartControl generates each person separately from that person's caption and initial pose, so the two people do not interact: two people do not produce any contact (top), and the pusher walks through the other body (bottom).}
   \label{fig:dart}
\end{figure}

\paragraph{DartControl.}
Since \methodname{} has per-person control, one could also compare it with a baseline that generates each person with a single-person motion model. However, the two motions are then generated independently, so the people do not react to each other. DartControl~\cite{dartcontrol} is a text-conditioned motion model for one person. We run its released weights once per person, with that person's per-person caption and initial pose, and place the two outputs in the same scene using first-frame alignment. \cref{fig:dart} shows typical failures.

\section{More results}
\label{app:more_results}

\begin{table*}[t!]
\centering
\small
\setlength{\tabcolsep}{4pt}
\caption{\textbf{Two-stage estimation and co-generation} on all 200 test samples. PromptHMR~\cite{prompthmr}, CoMotion~\cite{comotion} and Human3R~\cite{human3r} estimate the motion from the video of Wan2.2~\cite{wan22}, of MiniMax-H3~\cite{minimaxh3} or of \methodname{}, while the last row is the motion that \methodname{} generates together with its video. Every estimator scores better on the video of \methodname{} than on the video of Wan2.2. $^{\ddagger}$Computed on the 100 in-distribution samples only, against their Inter-X recordings.}
\begin{tabular}{@{}l cccc cc cc@{}}
\toprule
& \multicolumn{4}{c}{Text alignment} & \multicolumn{2}{c}{Physical metrics} & \multicolumn{2}{c}{Realism$^{\ddagger}$} \\
\cmidrule(lr){2-5}\cmidrule(lr){6-7}\cmidrule(l){8-9}
Method & R@1 $\uparrow$ & R@2 $\uparrow$ & R@3 $\uparrow$ & MM Dist $\downarrow$ & Pen.\,\% $\downarrow$ & Jitter $\downarrow$ & FID $\downarrow$ & FID$_{cd}$ $\downarrow$ \\
\midrule
Wan2.2$\mapsto$PromptHMR     & 0.202 & 0.337 & 0.439 & 5.215 & 1.365 & 4.093 & 6.574 & 17.054 \\
Wan2.2$\mapsto$CoMotion                    & 0.215 & 0.355 & 0.450 & 5.181 & 1.234 & 17.192 & 6.174 & 11.165 \\
Wan2.2$\mapsto$Human3R                      & 0.204 & 0.338 & 0.436 & 5.158 & 1.373 & 32.037 & 6.985 & 13.573 \\
\midrule
MiniMax-H3$\mapsto$PromptHMR              & 0.218 & 0.345 & 0.433 & 4.908 & 0.591 & 3.586 & 2.535 & 23.785 \\
\midrule
RoCoCo video$\mapsto$PromptHMR                             & \textbf{0.268} & \textbf{0.430} & \textbf{0.542} & \textbf{4.236} & 0.428 & \underline{3.551} & 0.945 & \textbf{2.624} \\
RoCoCo video$\mapsto$CoMotion                              & 0.232 & 0.385 & 0.505 & 4.392 & \textbf{0.326} & 13.369 & \textbf{0.817} & 9.090 \\
RoCoCo video$\mapsto$Human3R                               & \underline{0.263} & \underline{0.404} & \underline{0.516} & \underline{4.350} & 0.536 & 28.084 & \underline{0.907} & \underline{3.735} \\
\midrule
RoCoCo                                                     & 0.238 & 0.386 & 0.485 & 4.502 & \underline{0.399} & \textbf{2.586} & 1.234 & 7.413 \\
\bottomrule
\end{tabular}
\label{tab:pipelines}
\end{table*}

\begin{table}[t!]
  \centering
  \caption{\textbf{Video quality with more video generators} on all 200 test samples, in \%. We add MiniMax-H3~\cite{minimaxh3} and the motion-to-video task of \methodname{}, which receives the motion of Interact2Ar$^{\dagger}$. \methodname{} keeps the highest subject consistency, background consistency and motion smoothness. $^{\dagger}$Retrained on our processed data and with our in-sampler smoothing.}
  \resizebox{\columnwidth}{!}{%
  \begin{tabular}{@{}l ccccc@{}}
    \toprule
    Method & SC $\uparrow$ & BC $\uparrow$ & MS $\uparrow$ & AQ $\uparrow$ & IQ $\uparrow$ \\
    \midrule
    Interact2Ar$^{\dagger}$$\mapsto$Wan2.2 & 95.72 & 93.04 & 99.31 & 57.24 & \underline{74.04} \\
    Wan2.2                                            & 95.46 & 93.64 & 99.42 & 57.31 & \textbf{74.20} \\
    MiniMax-H3                                    & 91.00 & 91.31 & 99.18 & \textbf{60.26} & 73.64 \\
    \midrule
    Interact2Ar$^{\dagger}$$\mapsto$RoCoCo (motion-to-video)       & \underline{96.02} & \underline{94.60} & \underline{99.49} & 57.17 & 73.93 \\
    \midrule
    RoCoCo                                                         & \textbf{96.73} & \textbf{95.18} & \textbf{99.53} & \underline{57.37} & 73.74 \\
    \bottomrule
  \end{tabular}}
  \label{tab:video_more}
\end{table}

\paragraph{Results per split.}
We report the motion metrics separately on the ID and OOD samples in Tables~\ref{tab:motion_id} and~\ref{tab:motion_ood}. On ID samples, \methodname{} achieves the best MM Dist, penetration, jitter and FID. Its advantage is larger on OOD samples, where both variants of \methodname{} lead on all text-alignment metrics. We attribute this to co-generation, since the pretrained video model helps the motion to follow interactions that the training data does not cover. Post-training further lowers penetration on both splits, in line with its 3D-aware objective.

\begin{figure*}[p!]
    \centering
    \includegraphics[width=\linewidth]{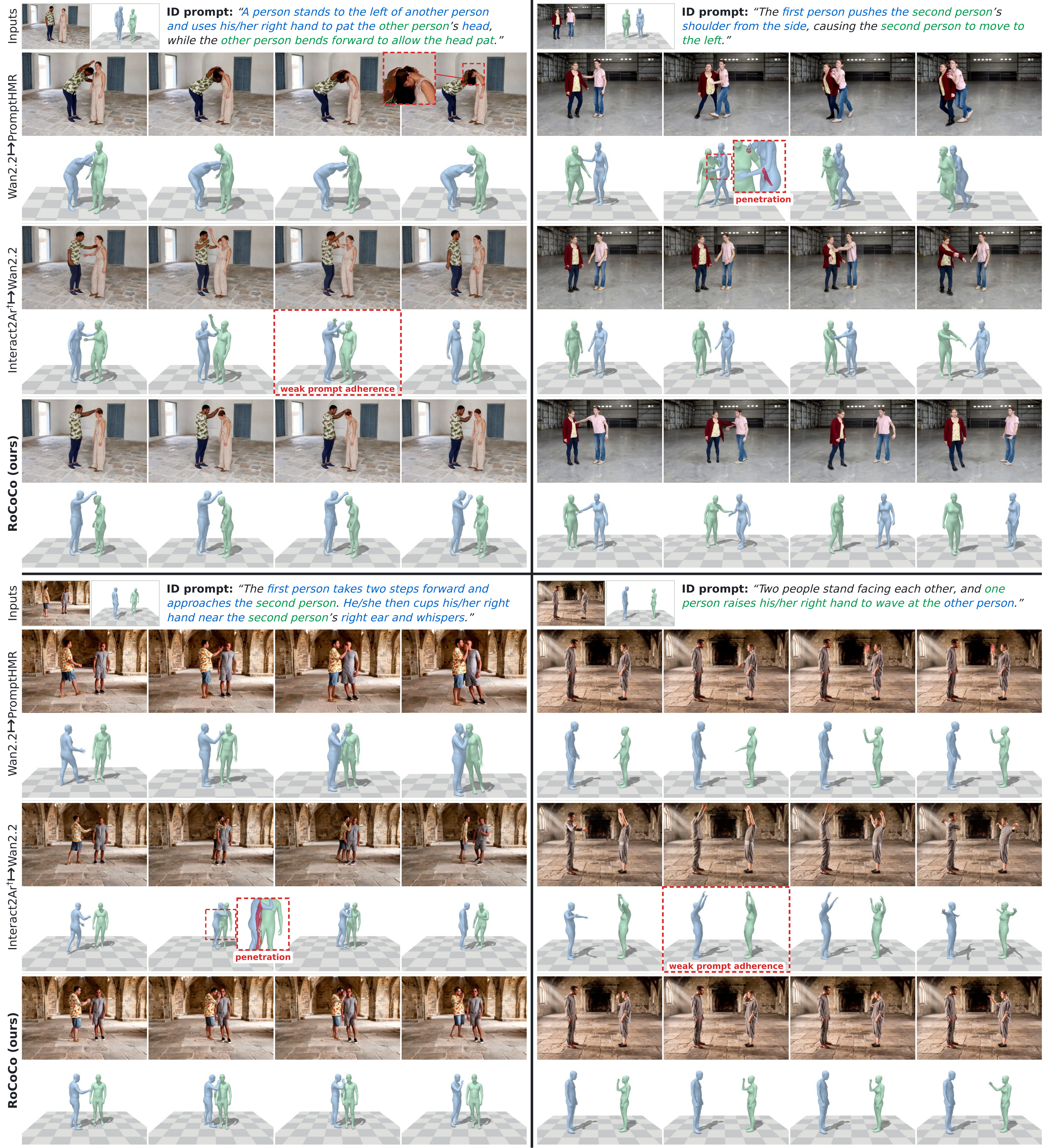}
    \caption{\textbf{Qualitative comparison on in-distribution prompts.} Each example shows the first frame, the initial poses and the interaction caption, colored by the per-person caption given to each person. We compare with the two-stage baselines Wan2.2$\mapsto$PromptHMR and Interact2Ar$^{\dagger}$$\mapsto$Wan2.2. Red marks highlight their failures, and close-ups show video artifacts or penetration. \methodname{} gives each action to the person of its per-person caption. To see the full animations, please refer to our project page.}
    \label{fig:main_qualitative_ID}
\end{figure*}

\paragraph{Qualitative comparison on ID samples.}
\cref{fig:main_qualitative_ID} compares \methodname{} with the two-stage baselines on four ID samples. Wan2.2$\mapsto$PromptHMR produces video artifacts, such as the fused heads in the head pat, and its estimated bodies penetrate in the push. Interact2Ar$^{\dagger}$$\mapsto$Wan2.2 shows weak prompt adherence, as nobody bends for the head pat and both people wave, while its bodies penetrate in the whisper. In contrast, \methodname{} gives each action to the person of its per-person caption, and its video and 3D motion agree.

\begin{figure*}[p!]
    \centering
    \includegraphics[width=\linewidth]{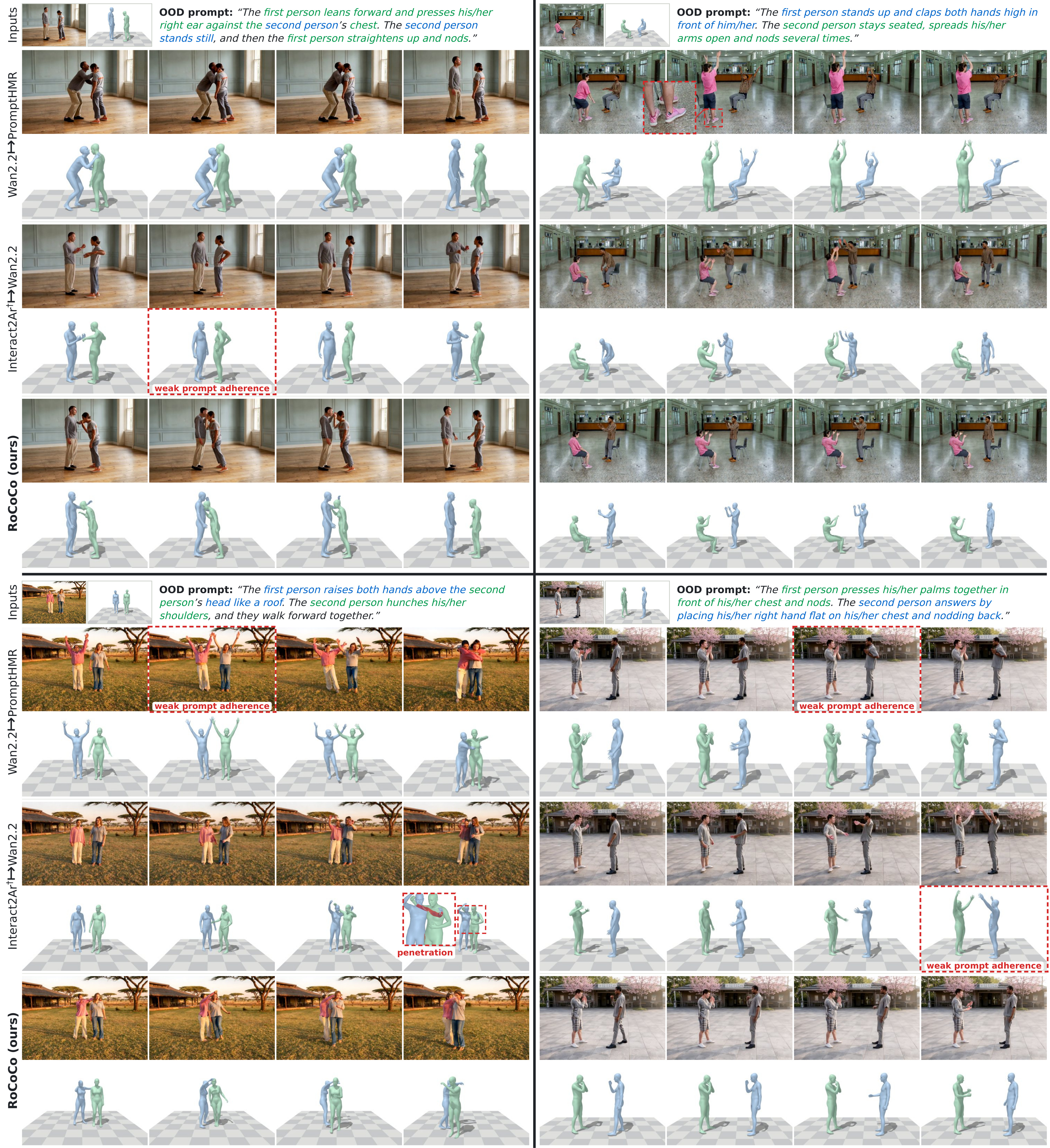}
    \caption{\textbf{Qualitative comparison on out-of-distribution prompts.} The layout follows \cref{fig:main_qualitative_ID}. The interactions are outside the Inter-X categories and the first frames are generated. The baselines mostly show weak prompt adherence, whereas \methodname{} follows the per-person captions. To see the full animations, please refer to our project page.}
    \label{fig:main_qualitative_OOD}
\end{figure*}

\paragraph{Qualitative comparison on OOD samples.}
On the four OOD samples of \cref{fig:main_qualitative_OOD}, weak prompt adherence becomes the main failure of both baselines, since both people tend to perform the same action. \methodname{} still follows the two per-person captions in these samples.

\begin{figure*}[p!]
    \centering
    \includegraphics[width=\linewidth]{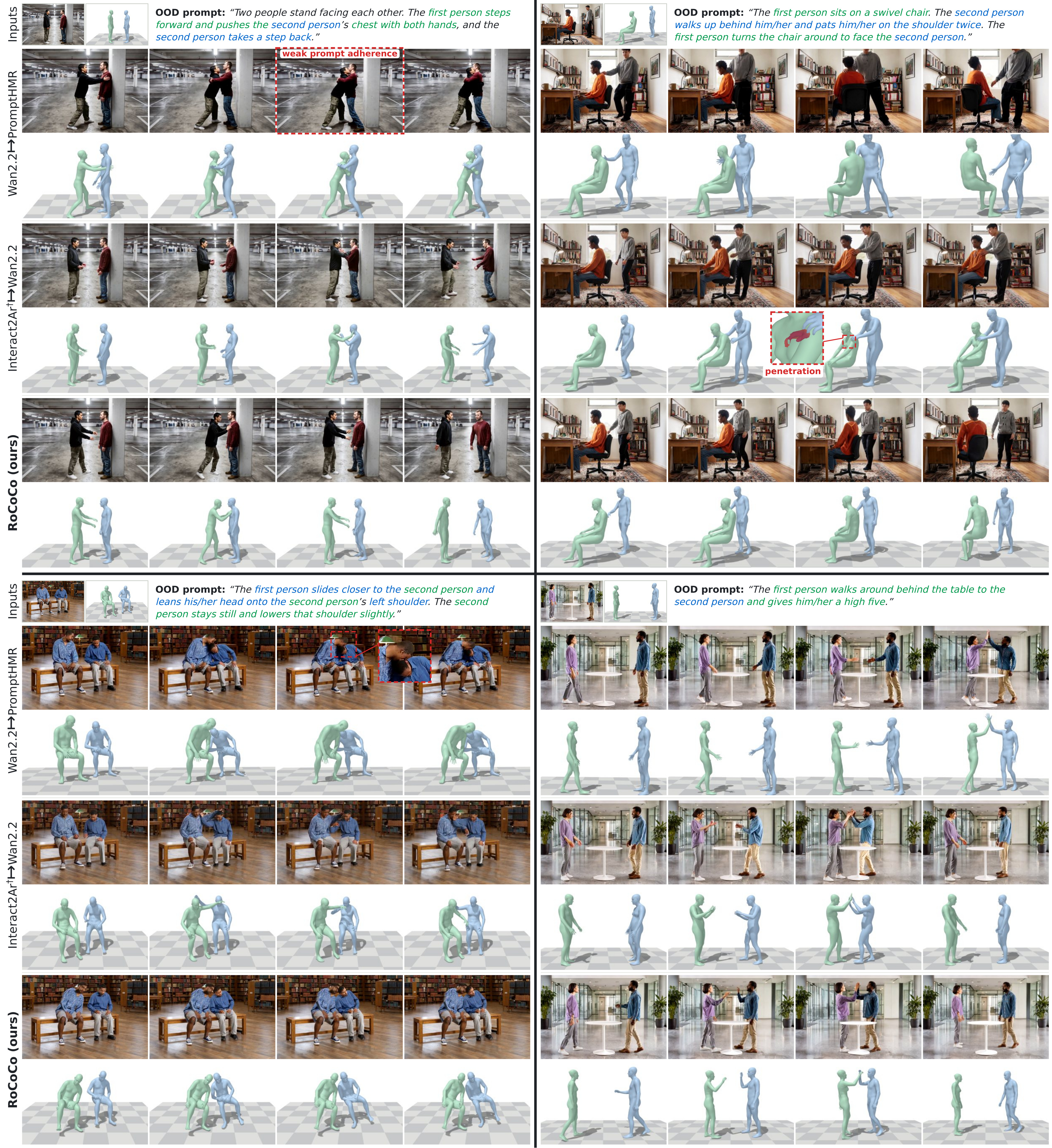}
    \caption{\textbf{Qualitative comparison on scene-aware out-of-distribution prompts.} The first frames contain a pillar, a swivel chair, a bench and a table that the interaction has to respect. \methodname{} adapts the interaction to the pillar and the swivel chair. To see the full animations, please refer to our project page.}
    \label{fig:scene_aware}
\end{figure*}

\paragraph{Scene-aware prompts.}
We demonstrate scene awareness inherited from the video branch in \cref{fig:scene_aware}. With \methodname{}, the pushed person does not step back through the pillar but moves along it, and the seated person turns the swivel chair towards the other, both in the video and in the 3D motion. In contrast, Wan2.2$\mapsto$PromptHMR turns the push into an embrace, and Interact2Ar$^{\dagger}$, which does not see the image, does not turn the chair. This suggests that co-generation passes the scene awareness of the video model on to the 3D motion.

\begin{figure}[t!]
    \centering
    \includegraphics[width=\linewidth]{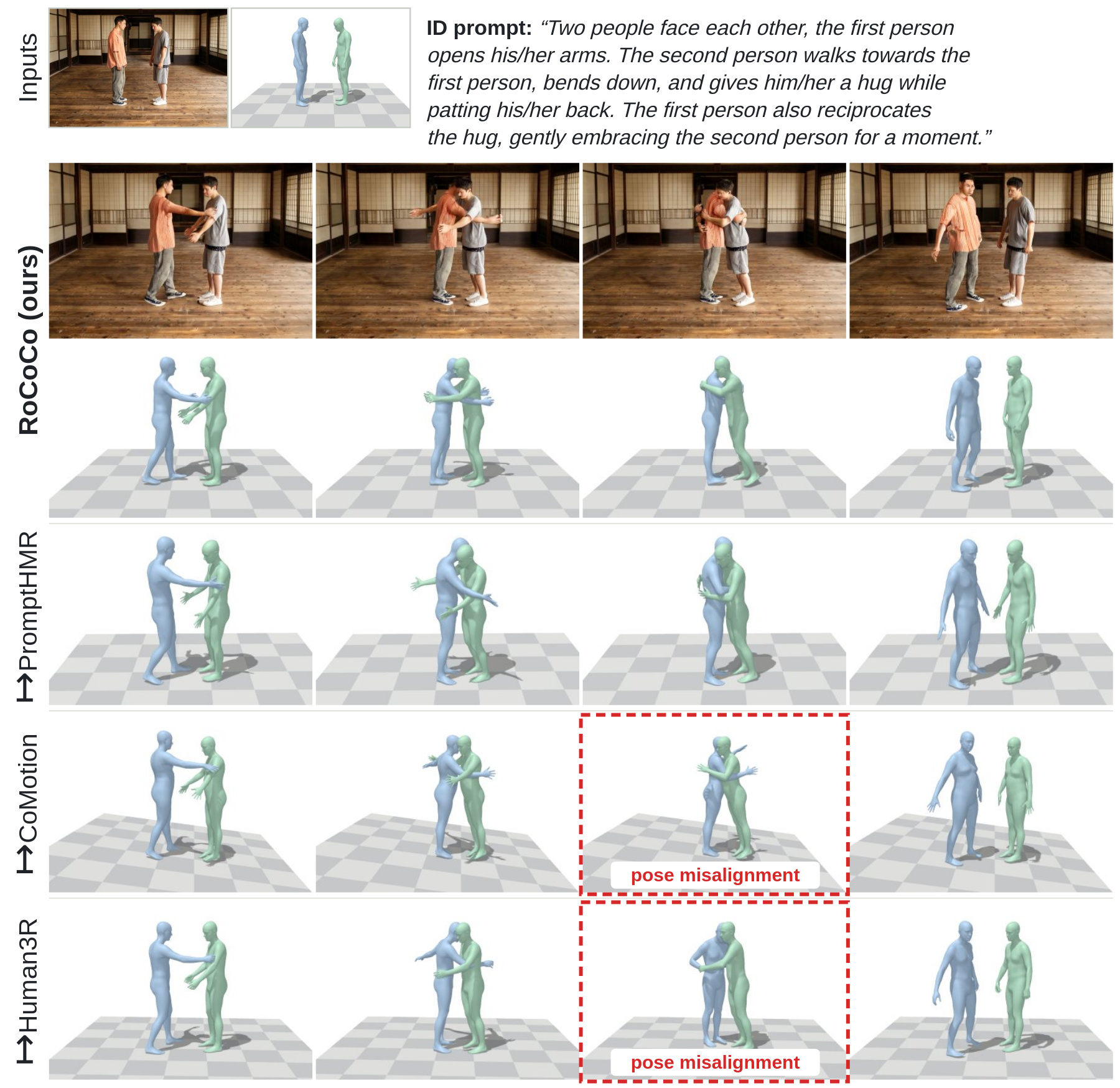}
    \caption{\textbf{Pose estimation on our videos.} The video and 3D motion co-generated by \methodname{} for an ID sample, followed by the motion that PromptHMR, CoMotion and Human3R estimate from that video. PromptHMR reproduces the co-generated hug, while CoMotion and Human3R misplace the arms and the body, marked in red.}
    \label{fig:pose_ours}
\end{figure}

\paragraph{Other pose estimators and a stronger video model.}
A two-stage method could improve with another pose estimator or a stronger video model. To test this, we replace PromptHMR with CoMotion~\cite{comotion} and Human3R~\cite{human3r} on the same Wan2.2 videos. We also replace Wan2.2 with MiniMax-H3~\cite{minimaxh3}, which generates the video from the same first frame and interaction caption with its native settings, and we run the three estimators on the videos of \methodname{} (\cref{app:baselines}). Table~\ref{tab:pipelines} reports the motion metrics and Table~\ref{tab:video_more} the video quality. Neither change closes the gap to \methodname{}. Swapping the estimator on the Wan2.2 videos gives similar text alignment but far more jitter, while MiniMax-H3 lowers penetration and FID but yields the least realistic inter-person distances. In contrast, every estimator improves on all metrics when it runs on our videos, which suggests that a video generated together with 3D motion shows interactions that are easier to reconstruct in 3D. Among them, PromptHMR on our videos obtains the best text alignment. Our co-generated motion is close behind these estimates and ahead of all estimates from Wan2.2 and MiniMax-H3 videos, while it is produced in a single stage together with the video and is the smoothest. In video quality, \methodname{} keeps the highest subject consistency, background consistency and motion smoothness.

\paragraph{Pose estimation on our videos.}
\cref{fig:pose_ours} shows the three estimators on one of our videos. PromptHMR recovers the hug of the co-generated motion, which indicates that our video and motion describe the same interaction. In contrast, CoMotion points the arms past the other body, and Human3R turns one person towards the camera with the hands at the waist. 

\begin{figure*}[t!]
    \centering
    \includegraphics[width=0.95\linewidth]{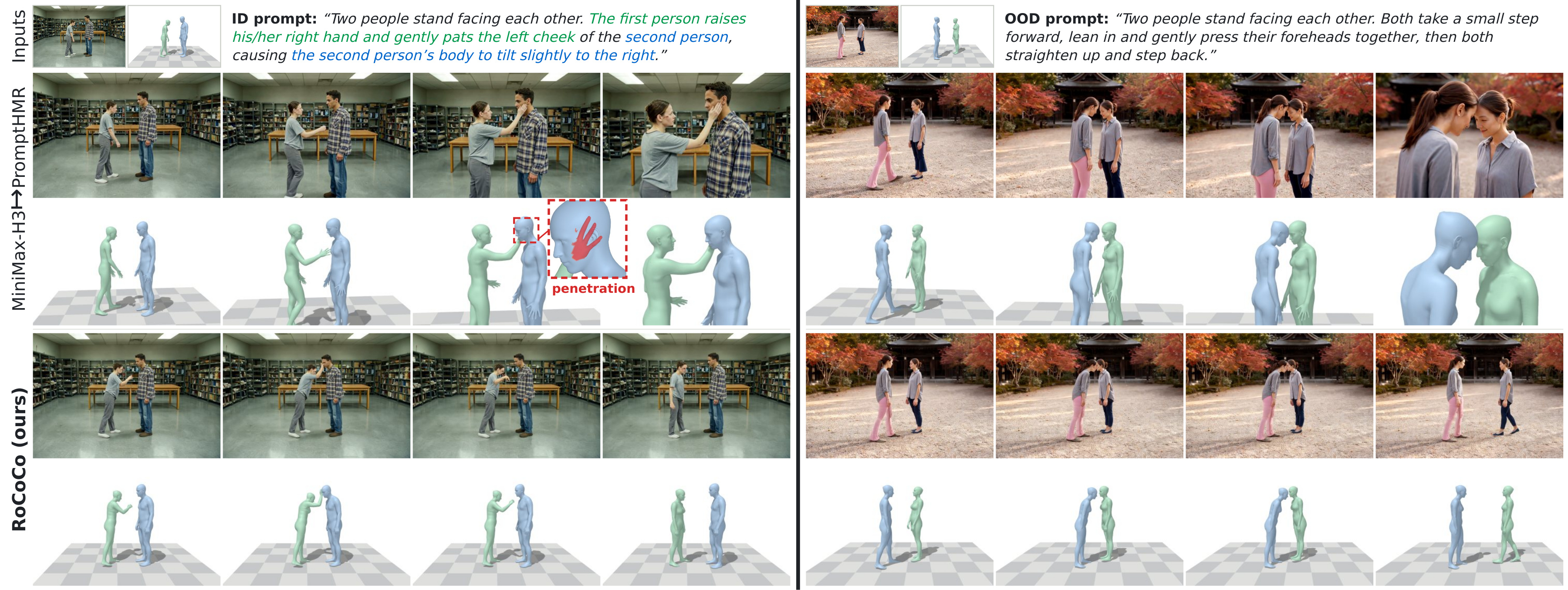}
    \caption{\textbf{Comparison with a stronger video model.} MiniMax-H3$\mapsto$PromptHMR replaces Wan2.2 with MiniMax-H3 in the two-stage baseline. Its camera moves towards the people until only a part of the bodies is visible, and the estimated hand penetrates the head in the first example.}
    \label{fig:minimax}
\end{figure*}

\paragraph{Stronger video model.}
\cref{fig:minimax} compares \methodname{} with MiniMax-H3$\mapsto$PromptHMR. Run with its native settings, MiniMax-H3 moves the camera towards the people, so its later frames show only a part of the bodies and the estimator has to guess the rest. In the first example, PromptHMR places the patting hand inside the head although it rests on the cheek in the video. In the second, the camera closes in until only the heads and shoulders are visible, and the step back at the end of the prompt is never shown. This shows that in two-stage methods pose estimation tends to fail even with a stronger video backbone. \methodname{} keeps both people fully in view, and its 3D motion follows its video.

\begin{figure}[t!]
    \centering
    \includegraphics[width=0.77\linewidth]{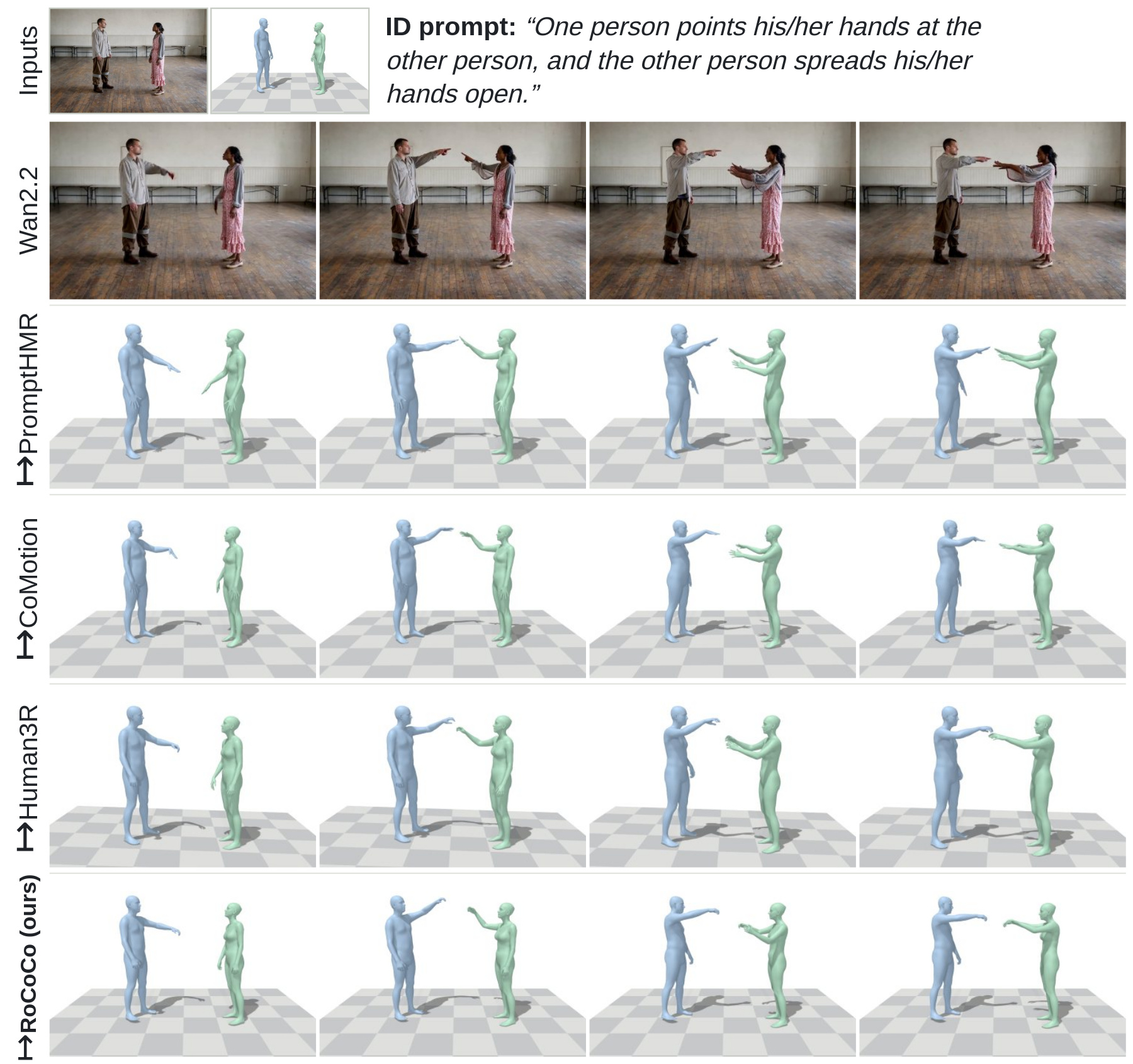}
    \caption{\textbf{Video-to-motion on Wan2.2 videos.} For the Wan2.2 video of an ID sample, we show the 3D motion estimated by PromptHMR, CoMotion, Human3R and the video-to-motion task of \methodname{}. All four follow the video.}
    \label{fig:pose_wan}
\end{figure}

\paragraph{Video-to-motion and motion-to-video.}
Since \methodname{} is also trained on video-to-motion and motion-to-video, it can replace either stage of a two-stage method (\cref{app:baselines}). For video-to-motion, Table~\ref{tab:v2m} compares it with the three pose estimators on the same Wan2.2 videos. \methodname{} matches the three pose estimators in R-precision with a penetration close to the best, and its motion is far smoother than that of CoMotion and Human3R, although it is not trained as a pose estimator. \cref{fig:pose_wan} shows an example, in which the video-to-motion output of \methodname{} follows the pointing and the open hands of the video as closely as the three estimators. Note that the roles cannot be controlled in this setting, since the Wan2.2 video is generated from the first frame and the interaction caption, without per-person captions, and every method can only follow it. 

\begin{figure}[t!]
    \centering
    \includegraphics[width=\linewidth]{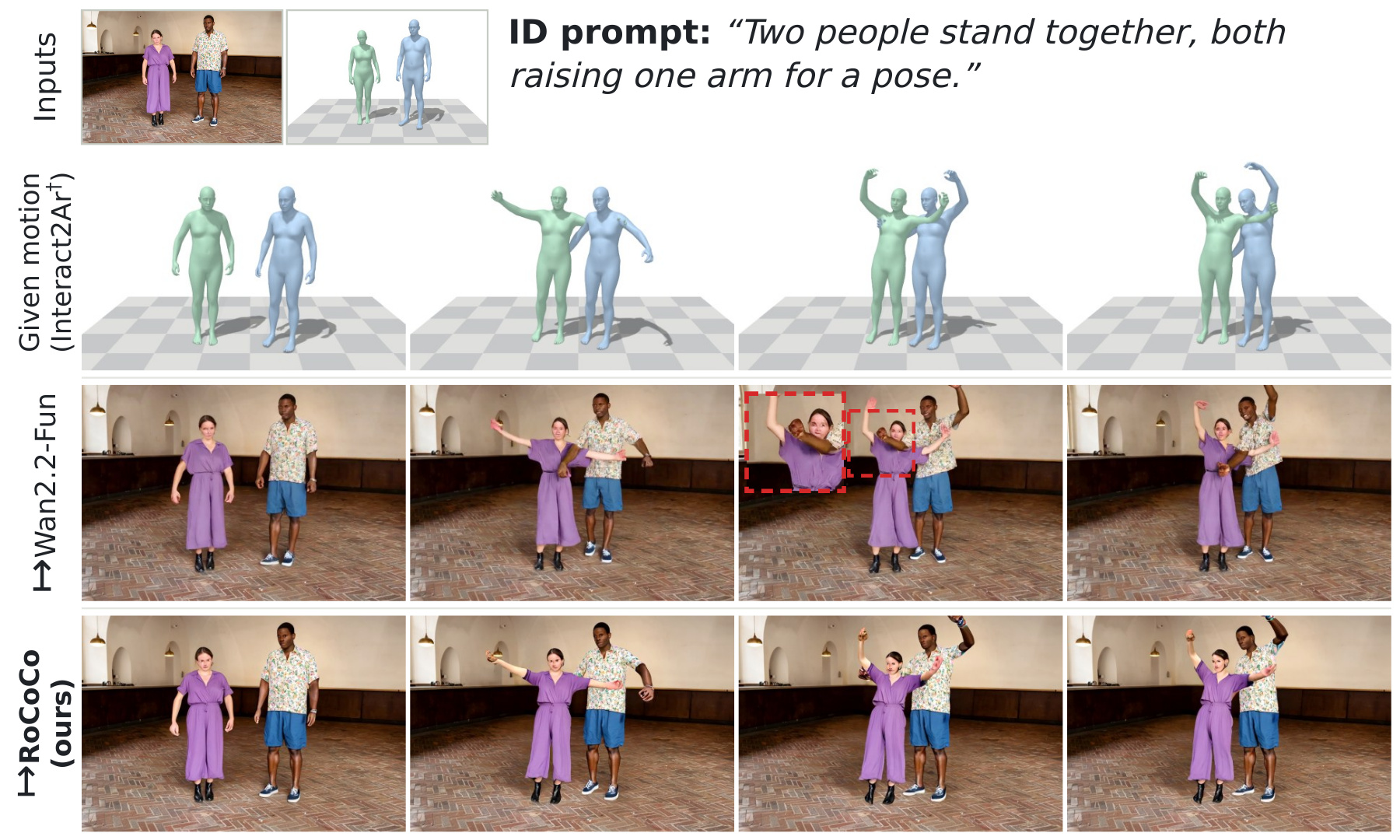}
    \caption{\textbf{Motion-to-video from the same given motion.} A motion generated by Interact2Ar$^{\dagger}$ (top) is turned into video by Wan2.2, which receives it as a 2D skeleton video, and by \methodname{}, which receives it as 3D motion tokens. Wan2.2 draws the arm of the person behind in front of the other person (close-up), while \methodname{} keeps the depth order and the background.}
    \label{fig:m2v}
\end{figure}

For motion-to-video, \methodname{} receives the motion of Interact2Ar$^{\dagger}$, the first frame and the captions. Compared with Wan2.2 given the same motion, which is the Interact2Ar$^{\dagger}$$\mapsto$Wan2.2 row of Table~\ref{tab:video_more}, it achieves higher subject consistency, background consistency and motion smoothness. \cref{fig:m2v} shows an example in which one person stands in front of the other. There, Wan2.2 draws the arm of the person behind in front of the other person, while \methodname{} keeps the depth order and the background of the first frame. 

\begin{table*}[h!]
\centering
\small
\setlength{\tabcolsep}{4pt}
\caption{\textbf{Video-to-motion} on the 200 videos that Wan2.2~\cite{wan22} generates for the test samples. The video-to-motion task of \methodname{} receives the video and the initial poses, without captions, and is compared with three pose estimators on the same videos. It matches the estimators in R-precision with a far smoother motion than CoMotion and Human3R. $^{\ddagger}$Computed on the 100 in-distribution samples only, against their Inter-X recordings.}
\begin{tabular}{@{}l cccc cc cc@{}}
\toprule
& \multicolumn{4}{c}{Text alignment} & \multicolumn{2}{c}{Physical metrics} & \multicolumn{2}{c}{Realism$^{\ddagger}$} \\
\cmidrule(lr){2-5}\cmidrule(lr){6-7}\cmidrule(l){8-9}
Method & R@1 $\uparrow$ & R@2 $\uparrow$ & R@3 $\uparrow$ & MM Dist $\downarrow$ & Pen.\,\% $\downarrow$ & Jitter $\downarrow$ & FID $\downarrow$ & FID$_{cd}$ $\downarrow$ \\
\midrule
Wan2.2$\mapsto$PromptHMR     & 0.202 & 0.337 & 0.439 & 5.215 & 1.365 & \textbf{4.093} & \underline{6.574} & 17.054 \\
Wan2.2$\mapsto$CoMotion                    & \underline{0.215} & \underline{0.355} & \underline{0.450} & \underline{5.181} & \textbf{1.234} & 17.192 & \textbf{6.174} & \textbf{11.165} \\
Wan2.2$\mapsto$Human3R                      & 0.204 & 0.338 & 0.436 & \textbf{5.158} & 1.373 & 32.037 & 6.985 & 13.573 \\
\midrule
Wan2.2$\mapsto$RoCoCo (video-to-motion)                    & \textbf{0.222} & \textbf{0.360} & \textbf{0.451} & 5.313 & \underline{1.243} & \underline{5.990} & 7.405 & \underline{12.493} \\
\bottomrule
\end{tabular}
\label{tab:v2m}
\end{table*}

\begin{table*}[h]
\centering
\caption{\textbf{More ablations} on the 100 in-distribution test samples, with 41-frame variants trained for 3,000 iterations. The first two variants are sampled without smoothing and are compared with $K=0$. The middle rows apply in-sampler smoothing over the last $K$ of the 50 sampling steps, and the last row is the 41-frame model with $K=20$, the setting of \methodname{}. Freezing the video model lowers nearly every metric, and smoothing the last steps removes most of the jitter.}
\resizebox{\textwidth}{!}{%
\begin{tabular}{@{}l cccc ccccc cc@{}}
\toprule
& \multicolumn{4}{c}{Motion} & \multicolumn{5}{c}{VBench} & \multicolumn{2}{c}{Role control} \\
\cmidrule(lr){2-5}\cmidrule(lr){6-10}\cmidrule(l){11-12}
Variant & R@1 $\uparrow$ & FID $\downarrow$ & FID$_{cd}$ $\downarrow$ & Jitter $\downarrow$
  & SC $\uparrow$ & BC $\uparrow$ & MS $\uparrow$ & AQ $\uparrow$ & IQ $\uparrow$
  & Acc.\ $\uparrow$ & VLM acc.\ $\uparrow$ \\
\midrule
w/o $\mathcal L_{\mathrm{RecCAR}}$ & \textbf{0.287} & \textbf{3.357} & 3.584 & 3.926
  & 97.16 & 95.70 & 99.51 & \textbf{57.69} & 74.42 & 76.0 & \textbf{67.0} \\
w/ frozen video model    & 0.265 & 4.364 & 4.361 & 4.184
  & 95.68 & 93.79 & 99.02 & 57.21 & \textbf{74.54} & 71.0 & 63.0 \\
\midrule
$K=0$                    & \underline{0.280} & 3.927 & 3.040 & 3.651
  & 97.28 & 95.83 & \textbf{99.52} & 57.42 & 74.49 & \textbf{79.0} & 66.0 \\
$K=10$                   & 0.277 & 3.937 & 2.986 & 2.272
  & \textbf{97.29} & \textbf{95.88} & \textbf{99.52} & 57.42 & 74.46 & \textbf{79.0} & \textbf{67.0} \\
$K=30$                   & 0.276 & \underline{3.915} & \underline{2.970} & \underline{2.243}
  & 97.28 & \underline{95.86} & \textbf{99.52} & 57.47 & \underline{74.50} & 78.0 & 64.0 \\
$K=50$                   & 0.266 & 3.957 & \textbf{2.949} & \textbf{2.238}
  & \textbf{97.29} & 95.79 & \textbf{99.52} & 57.54 & 74.48 & 77.0 & 65.0 \\
\midrule
RoCoCo (41 frames)       & 0.277 & 3.946 & 2.983 & 2.249
  & \textbf{97.29} & 95.81 & \textbf{99.52} & \underline{57.67} & 74.47 & 78.0 & 66.0 \\
\bottomrule
\end{tabular}}
\label{tab:more_ablations}
\end{table*}

\begin{table*}[h]
\centering
\caption{\textbf{Post-training variants} on all 200 test samples. $w$ is the weight of the NFT model in the interpolation. Pen.\,\% is also given on the 100 ID and the 100 OOD samples, and FID and FID$_{cd}$ are computed on the ID samples. Video metrics are VBench scores in \%. Interpolating with $w=0.5$ (\methodname{}) lowers both penetration and FID relative to the model without post-training.}
\label{tab:app_abl}
\small
\setlength{\tabcolsep}{4.5pt}
\begin{tabular}{lcccccccccc}
\toprule
 & & \multicolumn{4}{c}{Geometry} & \multicolumn{2}{c}{Distribution} & \multicolumn{3}{c}{Video} \\
\cmidrule(lr){3-6}\cmidrule(lr){7-8}\cmidrule(lr){9-11}
Variant & Smoothing & Pen.\,\% $\downarrow$ & Pen.\,\% ID $\downarrow$ & Pen.\,\% OOD $\downarrow$ & Jitter $\downarrow$ & FID $\downarrow$ & FID$_{cd}$ $\downarrow$ & SC $\uparrow$ & BC $\uparrow$ & AQ $\uparrow$ \\
\midrule
w/o post-training & -- & 0.481 & 0.525 & 0.438 & 4.443 & 1.611 & \underline{5.017} & 96.77 & 95.18 & 57.39 \\
SFT only ($w=0$) & -- & 0.571 & 0.589 & 0.553 & 4.386 & \textbf{1.082} & \textbf{4.855} & 96.48 & 94.78 & 56.98 \\
NFT ($w=1$) & -- & \underline{0.357} & \underline{0.326} & 0.387 & 4.292 & 2.215 & 7.935 & \textbf{97.06} & \underline{95.40} & \textbf{57.61} \\
NFT ($w=1$) & \checkmark & \textbf{0.356} & \textbf{0.325} & 0.387 & \textbf{2.571} & 2.241 & 7.884 & \textbf{97.06} & \textbf{95.45} & 57.53 \\
$w=0.75$ & \checkmark & 0.370 & 0.377 & \underline{0.363} & \underline{2.572} & 1.616 & 7.969 & \underline{96.93} & 95.32 & \underline{57.56} \\
$w=0.5$ (RoCoCo) & \checkmark & 0.399 & 0.439 & \textbf{0.360} & 2.586 & \underline{1.234} & 7.413 & 96.73 & 95.18 & 57.37 \\
\bottomrule
\end{tabular}
\end{table*}

\begin{figure*}[h]
    \centering
    \includegraphics[width=\linewidth]{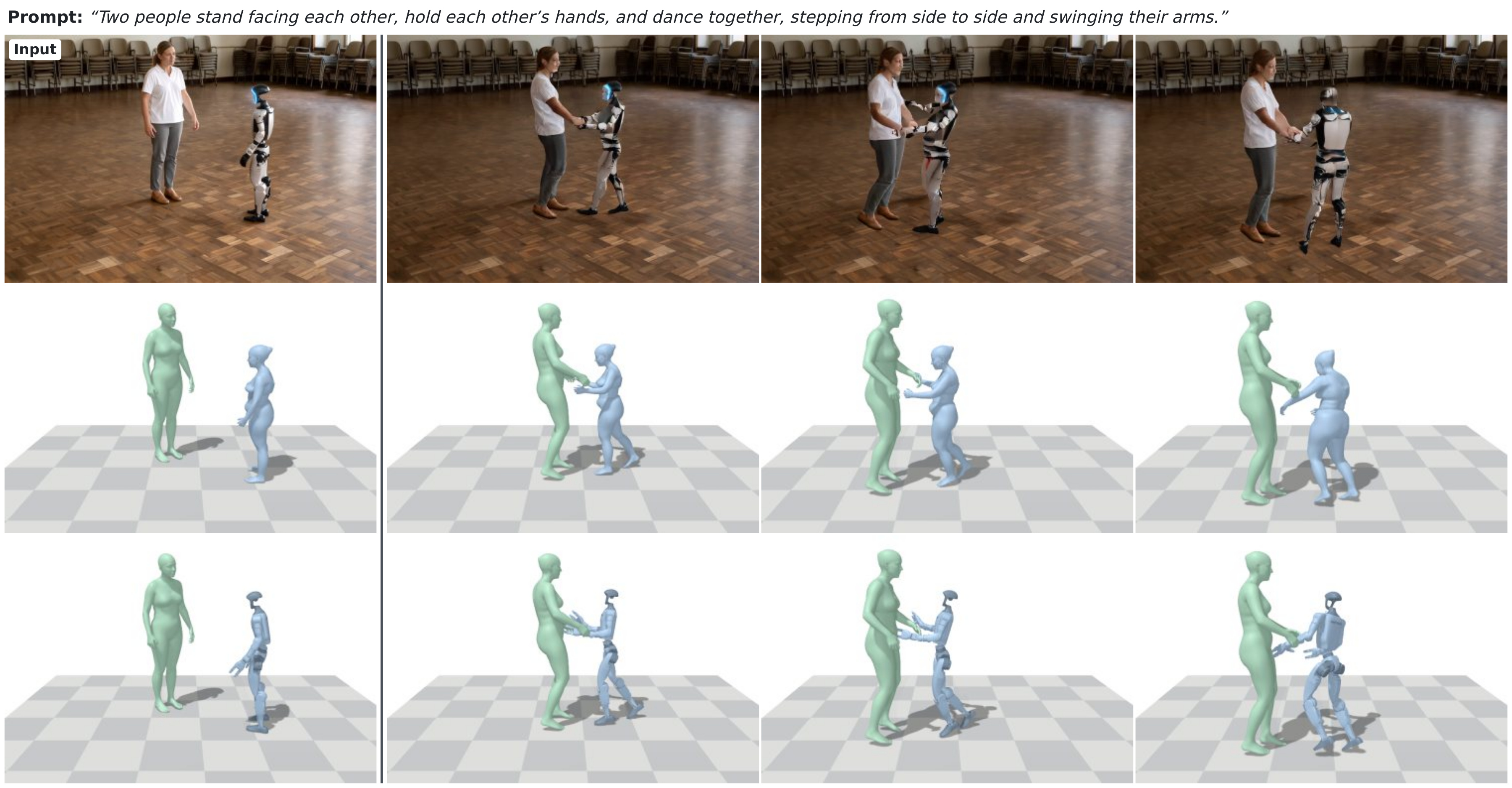}
    \caption{\textbf{Human--robot interaction.} The first frame shows a person and a Unitree G1 humanoid robot, and the robot takes one of the two person slots of \methodname{}. Rows show the generated video, the generated 3D motion, and the same motion retargeted to the G1 model. \methodname{} adapts to the robot's body.}
    \label{fig:robot_application}
\end{figure*}

\section{More ablations}
\label{app:more_ablations}
Table~\ref{tab:more_ablations} extends the ablation study with the same 41-frame setup and supports three design choices of \methodname{}.

\paragraph{Training the video model.}
Freezing the video model lowers nearly every metric, including both role accuracies. Co-generation therefore benefits from adapting the video branch to the motion, rather than only reading a fixed video prior.

\paragraph{Effect of the RecCAR loss.}
$\mathcal L_{\mathrm{RecCAR}}$~\cite{reccar} targets the coupling between video and motion, and its effect appears in the metrics that depend on this coupling. With it, the distances between the two people are more realistic, the motion is smoother and the video is slightly more consistent. Without it, R@1 and FID are better, while role accuracy is on par under the two judges. Since \methodname{} aims at interactions in which video and motion agree, we keep $\mathcal L_{\mathrm{RecCAR}}$.

\paragraph{Smoothing steps.}
Smoothing only the last few sampling steps already removes most of the jitter, and longer smoothing brings little further gain. Smoothing over more steps instead lowers role accuracy and, at $K=50$, text alignment, likely because the earlier steps still shape the action itself. $K=10$ and $K=20$ perform alike. We use $K=20$, which lowers jitter slightly further while keeping text alignment and role accuracy at the level of the unsmoothed model.

\paragraph{Post-training ablations.}
Table~\ref{tab:app_abl} compares the post-training variants on the 200 test samples. All variants start from the same base model and use the same test conditions and 50-step sampler. NFT denotes the model trained with the full objective above, SFT only the model trained without the preference term on $\mathcal{D}_{\mathrm{real}}$, and $w$ the weight of the NFT model in the weight interpolation, so that $w=1$ is NFT and $w=0$ is SFT only. Rows with smoothing use in-sampler smoothing with the settings of Table~\ref{tab:hyper}. The last row is \methodname{}.

The two trained models move the metrics in opposite directions. The NFT model lowers penetration the most, mainly on ID prompts, but raises FID and FID$_{cd}$. The SFT-only model lowers FID but raises penetration.

Interpolating the two models keeps most of both gains. \methodname{} ($w=0.5$) has lower penetration than the model without post-training, with the lowest OOD penetration among all variants, and a lower FID. With $w=0.75$, the model moves towards NFT: penetration falls further, but FID returns to the level of the model without post-training.

Post-training barely changes video quality: the NFT model slightly raises SC and BC, and the SFT-only model slightly lowers SC, BC and AQ.

\section{Applications}
\label{app:applications}

\paragraph{Human--robot interaction.}
\methodname{} assigns each per-person caption to one body in the image, and one of the two bodies can be a humanoid robot. \cref{fig:robot_application} shows such a sample. The first frame contains a person and a Unitree G1~\cite{unitreeg1} humanoid robot, generated with FLUX 3 Klein~\cite{flux3} as for the test set. The robot takes one person slot, whose initial body is scaled to the robot's height, and receives its own per-person caption. \methodname{} then co-generates the video and the motion of both slots without any change to the model, and it adapts to this body size even though our training data contains no such body proportions or robot images. Finally, we retarget the generated body of the robot's slot to the G1 model. For each frame, we solve for the root pose and the joint angles within their limits by least squares, so that the robot's hips, knees, ankles, shoulders, elbows and wrists match the generated joints, scaled to the robot's limb lengths. The video keeps the robot's appearance, and the robot dances with the person as its per-person caption asks. This shows the potential of \methodname{} for the training of human--robot interaction models.

\section{Limitations and future work}
\label{app:limitations}
\methodname{} currently supports only two-person interactions and has not been evaluated on larger groups. Extending it to more people would require additional motion slots and training data that captures coordination and contact among several people. Our training videos are rendered with a single static camera, and the motion is expressed in the frame of this camera, so \methodname{} generates static-camera videos. Supporting camera motion would require training data with camera trajectories and a motion representation that separates the camera from the people. Finally, the video quality remains bounded by the Wan2.2-TI2V-5B backbone, and we expect \methodname{} to benefit directly from stronger video models.

\section{LLM prompts}
\label{app:llm_prompts}
\begin{figure*}[p]
\centering
\includegraphics[width=\textwidth]{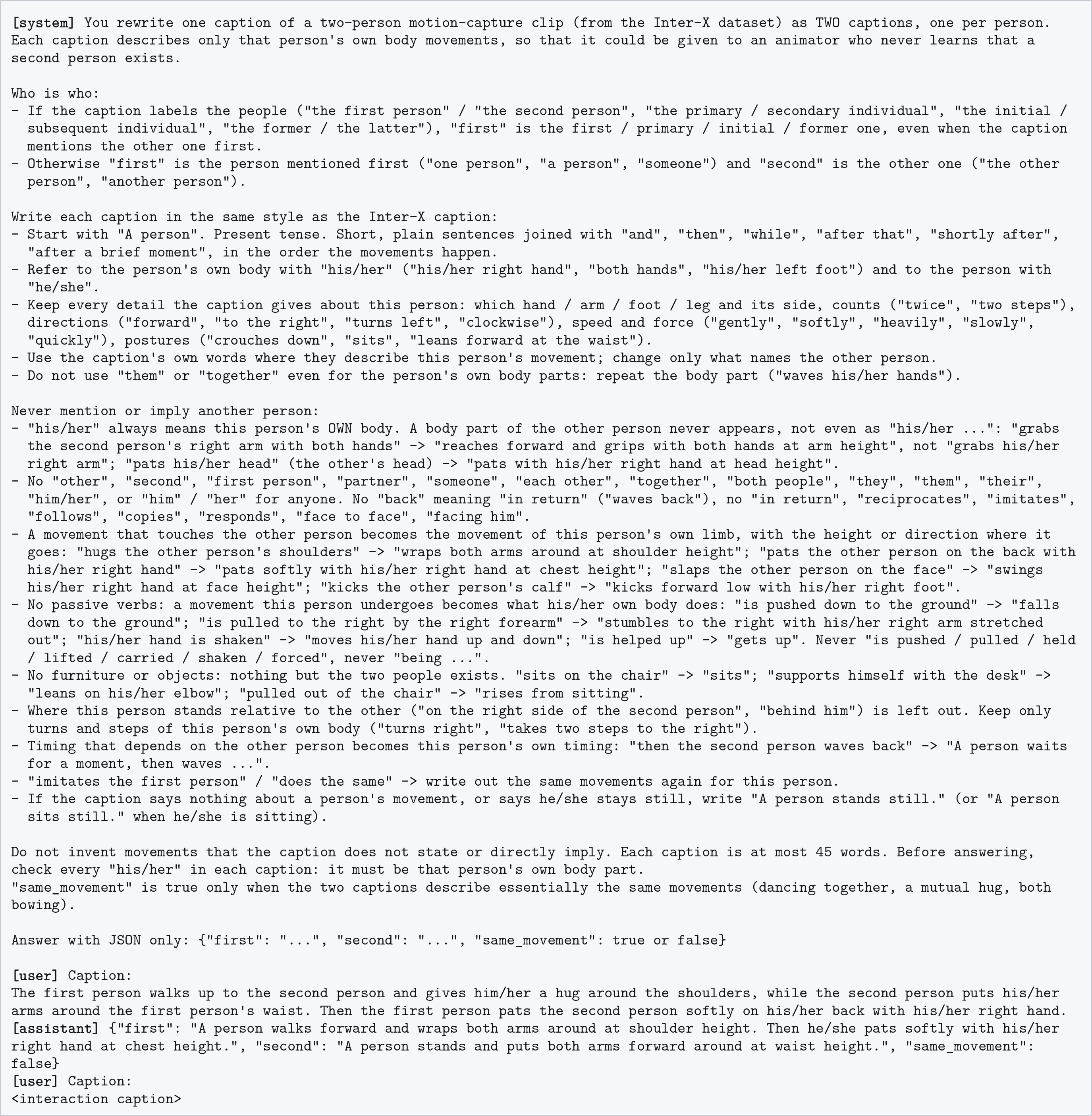}
\caption{\textbf{Caption-splitting prompt.} Prompt of Qwen3-VL-32B that splits an interaction caption into per-person captions. The system prompt is followed by 17 worked examples as earlier turns, one of them shown, and then the caption to split.}
\label{fig:prompt:split}
\end{figure*}

\begin{figure*}[p]
\centering
\includegraphics[width=\textwidth]{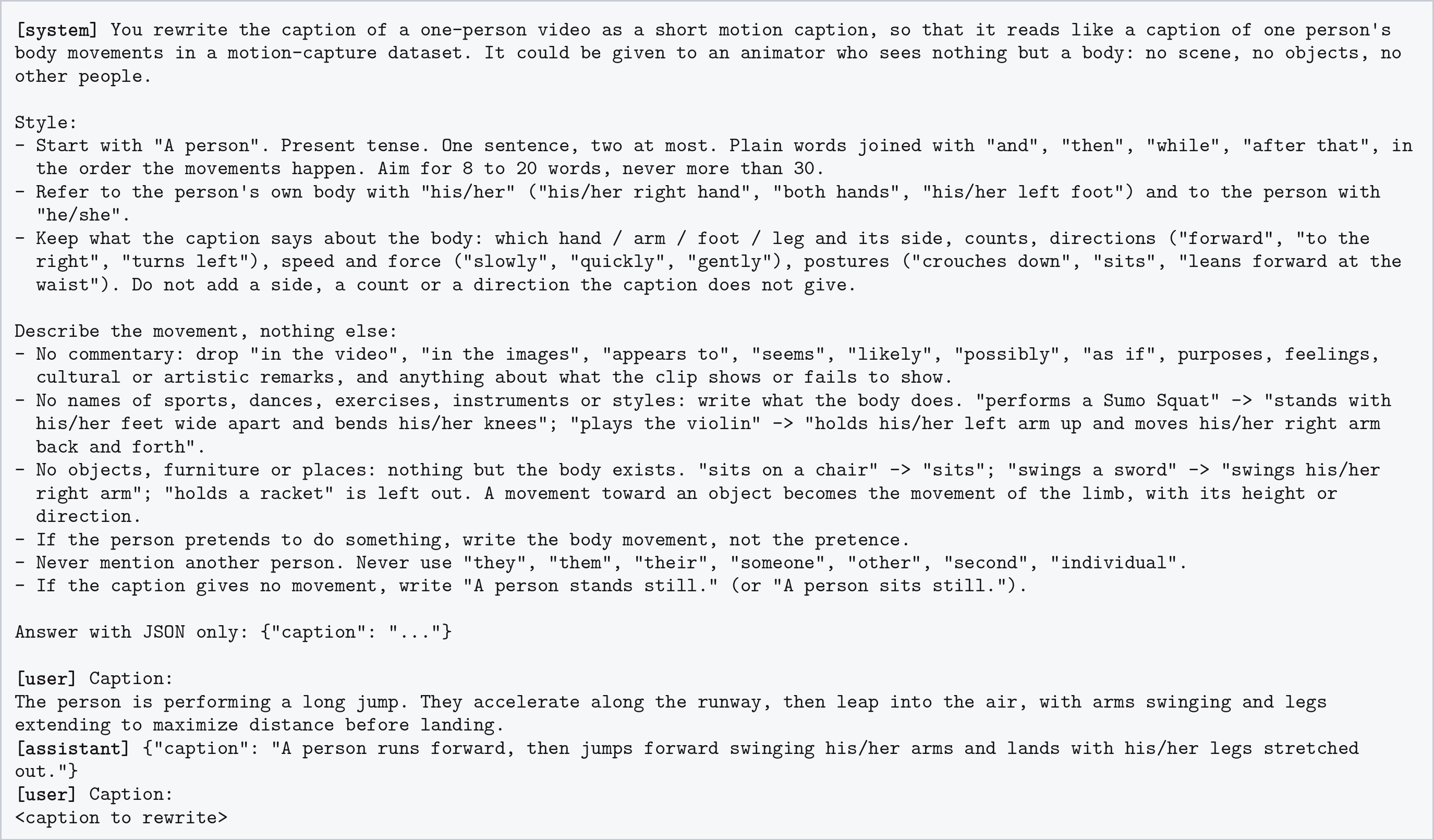}
\caption{\textbf{Caption-rewriting prompt.} Prompt of Qwen3-VL-32B that rewrites the caption of a single-person clip from Motion-X++ into its per-person caption. The system prompt is followed by ten worked examples as earlier turns, one of them shown, and then the caption to rewrite.}
\label{fig:prompt:motionx}
\end{figure*}

\begin{figure*}[p]
\centering
\includegraphics[width=\textwidth]{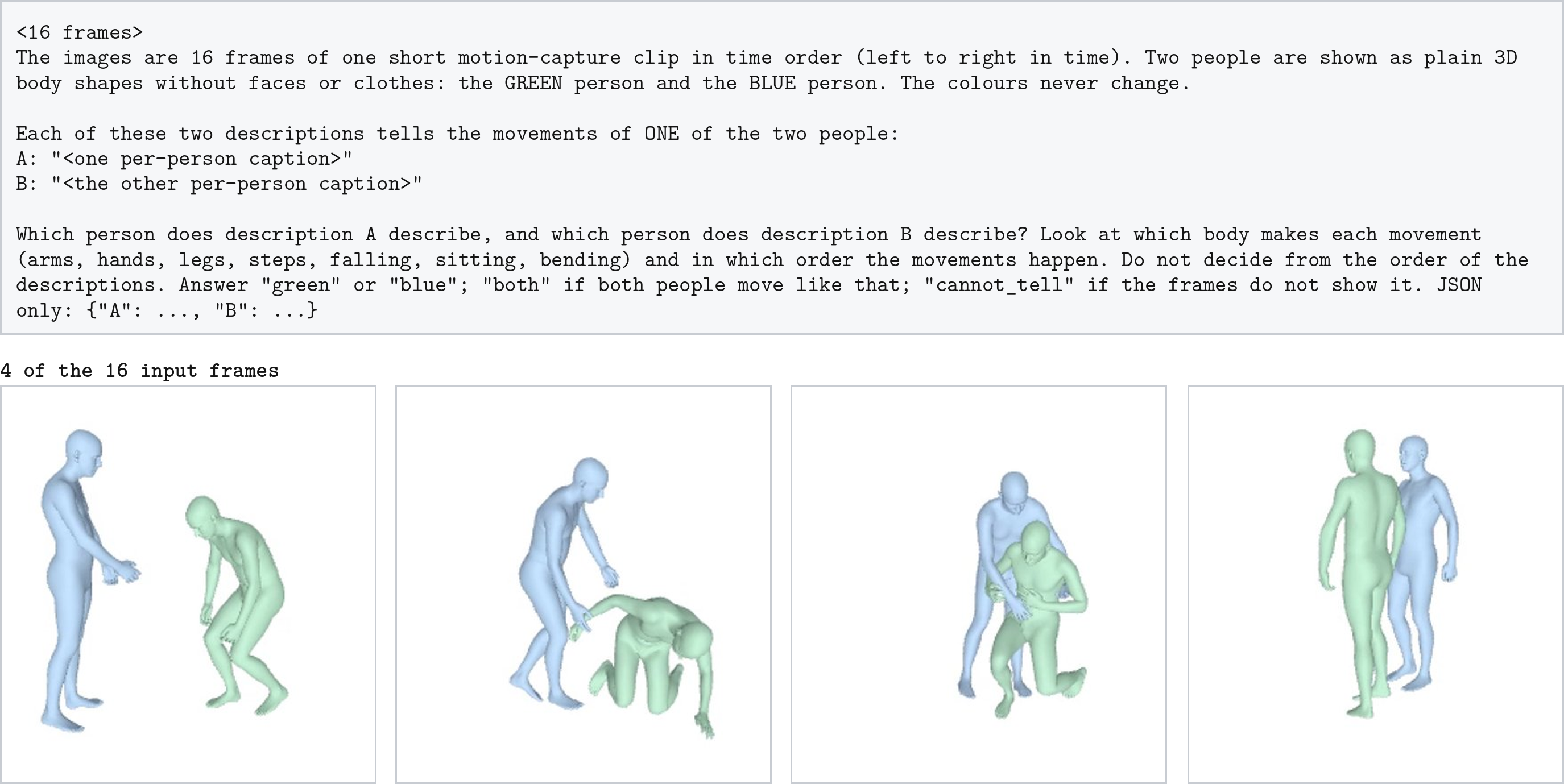}
\caption{\textbf{Role-assignment prompt.} Prompt of Qwen3-VL-32B that decides which body performs each per-person caption in the training data. It sees 16 frames of the recorded motion with the two bodies rendered in green and blue, four of them shown. Each clip is asked a second time with A and B exchanged.}
\label{fig:prompt:check}
\end{figure*}

\begin{figure*}[t]
\centering
\includegraphics[width=\textwidth]{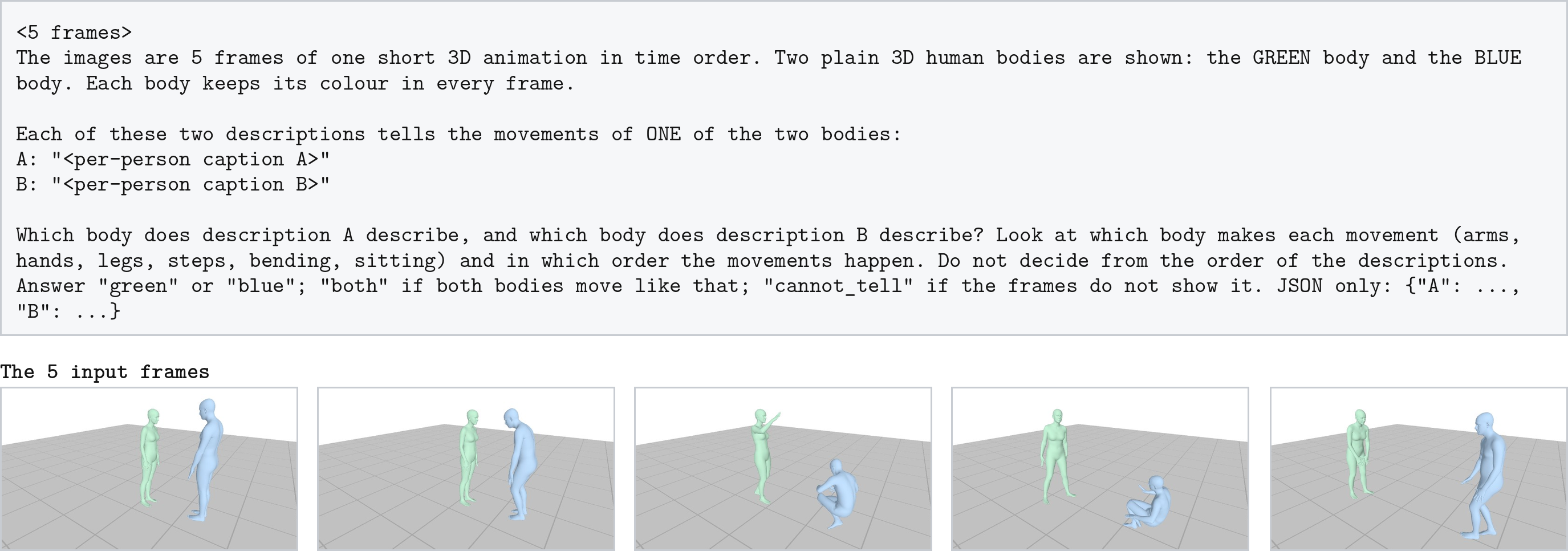}
\caption{\textbf{Role-judge prompt.} Prompt of GPT-6 Astra for VLM acc. It sees five frames of the two generated bodies drawn in green and blue, shown below the prompt, and answers in a JSON schema with the values green, blue, both or cannot\_tell. Each sample is asked four times, with both orders of the captions and both color assignments.}
\label{fig:prompt:judge}
\end{figure*}

\enlargethispage{\baselineskip}
We show four prompts used in our data processing and evaluation pipelines. Qwen3-VL-32B splits each interaction caption into per-person captions (\cref{fig:prompt:split}), and the per-person captions of the test set follow the same prompt. It also rewrites the captions of the single-person clips (\cref{fig:prompt:motionx}) and, for the training data, judges which body performs each per-person caption on rendered frames of the recorded motion (\cref{fig:prompt:check}). GPT-6 Astra judges the roles for VLM acc.\ (\cref{fig:prompt:judge}). 

\clearpage

